\documentclass[11pt]{article}
\usepackage[T1]{fontenc}
\usepackage[margin=1in]{geometry}
\usepackage{amsmath,amssymb,amsthm,mathtools,aliascnt}
\usepackage{enumitem}
\usepackage{graphicx}
\usepackage{xcolor}
\usepackage{hyperref}
\usepackage[nameinlink,noabbrev]{cleveref}
\hypersetup{colorlinks=true,linkcolor=blue,citecolor=blue,urlcolor=blue}

\newtheorem{theorem}{Theorem}[section]
\newaliascnt{proposition}{theorem}
\newtheorem{proposition}[proposition]{Proposition}
\aliascntresetthe{proposition}
\newaliascnt{corollary}{theorem}
\newtheorem{corollary}[corollary]{Corollary}
\aliascntresetthe{corollary}
\newaliascnt{lemma}{theorem}
\newtheorem{lemma}[lemma]{Lemma}
\aliascntresetthe{lemma}
\theoremstyle{definition}
\newaliascnt{definition}{theorem}
\newtheorem{definition}[definition]{Definition}
\aliascntresetthe{definition}
\newaliascnt{example}{theorem}
\newtheorem{example}[example]{Example}
\aliascntresetthe{example}
\theoremstyle{remark}
\newaliascnt{remark}{theorem}
\newtheorem{remark}[remark]{Remark}
\aliascntresetthe{remark}

\crefname{theorem}{theorem}{theorems}
\Crefname{theorem}{Theorem}{Theorems}
\crefname{proposition}{proposition}{propositions}
\Crefname{proposition}{Proposition}{Propositions}
\crefname{corollary}{corollary}{corollaries}
\Crefname{corollary}{Corollary}{Corollaries}
\crefname{lemma}{lemma}{lemmas}
\Crefname{lemma}{Lemma}{Lemmas}
\crefname{definition}{definition}{definitions}
\Crefname{definition}{Definition}{Definitions}
\crefname{example}{example}{examples}
\Crefname{example}{Example}{Examples}
\crefname{remark}{remark}{remarks}
\Crefname{remark}{Remark}{Remarks}

\newcommand{\dist}{\operatorname{dist}}
\newcommand{\sig}{\sigma}
\newcommand{\sigt}{\widetilde{\sigma}}
\newcommand{\ceps}{c_\varepsilon}

\title{Crosscut Model for Discovery and Insight}
\author{Ilya A. Shkrob\\
Argonne National Laboratory, S. Cass Avenue, Lemont IL 60439\\
\texttt{shkrob@anl.gov}}
\date{}

\begin{document}
\maketitle

\begin{abstract}
In a knowledge graph, discovery can arise by establishing a crosscut
between distant branches of knowledge, making previously
unrepresented relationships accessible in a new context. We develop a
graph-based framework for guiding the search for such connections. Its
central quantity is a nonnegative, generally directional pairwise
relevance score, estimated by regression-based comparisons or supplied
by another operational measure. Graph distance attenuates the modeled
accessibility of these relationships, and proposed crosscuts are
evaluated by the gain they produce in a graph-level functional. The
framework yields results on first links between remote regions, including disconnected ones (insights, in the narrow sense used here, when a positively weighted relation is lifted from remote to accessible), redundancy and
complementarity, intermediary interactions, the timing of connections,
candidate rankings, and the dependence of these rankings on
transferability and relevance profiles. Scores of all candidate first links follow from a single matrix expression and can be screened with a controlled error or pruned exactly. It combines operational relevance scores with structural analysis of how candidate connections change accessibility, providing a basis for AI-guided and autonomous discovery through the systematic generation, evaluation, and prioritization of new connections.
\end{abstract}

\section{Introduction}

Scientific discovery is difficult to define, as it is distinguished
from the simple collection of facts, which is an ordinary and often
low-impact part of scientific activity. A discovery has unexpectedness;
it is recognized for its explanatory importance; and it has
implications that change the place of observations and theories in
one's worldview. As autonomous discovery becomes increasingly
widespread, it matters that such systems deliver on their promise to
become a source of discoveries rather than extended fact-finding
campaigns. Discovery and its triggering insight thus become a
practical issue, for which we may not have a conceptual framework
suitable for implementation. This lack is the main motivation of the
study.

Retrospective looks at scientific discoveries suggest that the great
majority of them are not of the loftiest kinds that change entire
paradigms. Very often they are realizations that two phenomena, $A$
and $B$, belonging to seemingly different branches of knowledge, are
connected. The more distant such branches are, the more unexpected the
connection, and often the more prized, as it allows generalization and
the use of methods developed in one branch in another. This view of discovery as connection across separated bodies of knowledge has a long history: Koestler's bisociation \cite{koestler}, Swanson's literature-based discovery of links between literatures that do not cite one another \cite{swanson}, and analogical mapping between domains \cite{gentner}. In the
following we use ``discovery'' only in this narrow sense. In the same vein, an insight is the special case of discovery accomplished by the first connection between two previously remote branches, disconnected ones being the limiting case. These intuitions inform the model suggested below. The
purpose of the model is not to resolve philosophical disagreements or
to propose a theoretical doctrine. It is the practical need to
conceptualize and formalize some aspects of discovery and insight so
that they become amenable to practical implementation, and so that
discovery and more mundane fact accumulation and modeling can be
better distinguished.

\begin{figure}
    \centering
    \includegraphics[width=1\linewidth]{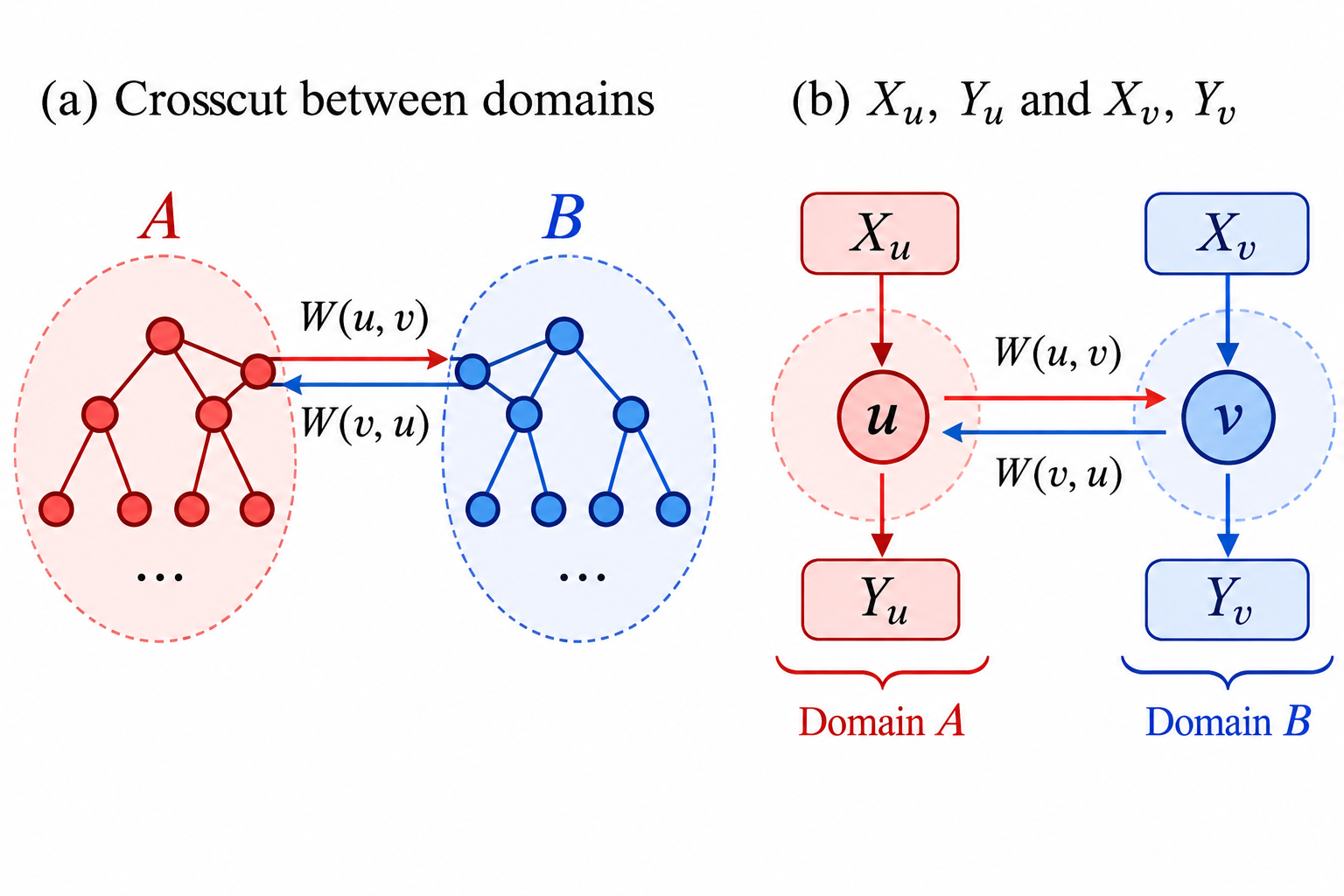}
    \caption{(a) Two branches $A$ and $B$ of the knowledge graph, remote from each other (in the limiting case, distinct connected components), and a crosscut that would join them. Relevance is directional: $W(v,u)$ scores the relevance of the source $u\in A$ for the target $v\in B$, and $W(u,v)$ the reverse; $u$ and $v$ need not be the endpoints of the crosscut. (b) Each node carries a response $Y$ and its own predictors $X$; $W(v,u)$ measures the gain in predicting $Y_v$ from $X_u$ beyond $X_v$.}
    \label{fig:tree}
\end{figure}

To do so, we use an already established structure, the knowledge
graph (Figure~\ref{fig:tree}a), whose nodes are notions and whose edges are relational
properties between them; different knowledge domains can be thought of
as different branches of a vast tree. A discovery of the type we
discuss is then a crosscut between the branches: the further these
branches are, the more unexpected such a discovery, and the more
connectivity it provides that leads to increasing explanatory ability,
the more prized it becomes. This prize requires validation of the
connection. We intentionally separate such validation from recognition
of the connection that comes first. That allows us to look at discovery
formally as augmentation of knowledge trees through optimization of
the modeled accessibility of relevant knowledge.

Specifically, we ask which connections between parts of knowledge are
worth making, where in the receiving part they should land, how
several connections combine, and when a connection becomes worth
making. To make the question computable we score each ordered pair of
nodes by how relevant the source node is for explaining the target node. Knowledge graphs \cite{hogan} and the completion of their missing relations by learned embeddings \cite{nickel,bordes,wang} address a different question, namely which relations are probably present; here we value a proposed connection by the accessibility it creates. A connection is valued by what it makes accessible: the
relevance-weighted accessibility between the nodes it brings closer.
The model does not price the effort of finding or building a
connection, except in the timing argument, nor does it value a
connection for the new concepts it may introduce. A connection is also
modeled as a single edge, whereas a real one may carry a richer
mapping.

In this picture, what is known at one tip of the tree is not automatically available at another, and availability fades with distance along the branches. A new link between two distant tips
raises the accessibility of each to the other, and by more the more it
shortens their distance. Whether that matters depends on how relevant
the two nodes are to each other, which the relevance score records.
Bridging between separated clusters is a familiar theme in accounts of
weak ties and structural holes \cite{granovetter,burt} and of
shortcuts \cite{watts}; here the value of a link is computed from the
weights of the pairs it connects.

Two terms carry the claims of the paper, and they are defined inside
the model (see \Cref{sec:crosscuts}). The accessibility of a pair of nodes at graph distance $d$ is $\rho^{d}$, and a pair is \emph{$\varepsilon$-unreachable} when its accessibility is at most a threshold $\varepsilon$; $\varepsilon=0$ means that no path joins the pair. A \emph{discovery from $A$ to $B$} is a crosscut that lifts at least one positively weighted ordered pair $(v,u)$, with $u\in A$ and $v\in B$, from $\varepsilon$-unreachable to accessible above $\varepsilon$; discovery is a before/after statement about representation, and it is directional. The branches need not be disconnected. They may be joined by routes of any length, provided the routes are long enough that every cross pair is $\varepsilon$-unreachable (the $\varepsilon$-remote branches of \Cref{def:remote}). Completely disconnected branches are the limiting case $\varepsilon=0$, in which the results below are exact; for $\varepsilon>0$ most of them hold with explicit corrections of order $\varepsilon$, and the exceptions are stated. A knowledge graph in use is typically connected, so $\varepsilon>0$ is the operational case and $\varepsilon=0$ the exactly solvable limit. A \emph{structural first link} is a single edge joining two remote branches. An \emph{insight} is a weighted discovery accomplished by such a first link. The distinction matters: the edge creates new accessible routes between cross-pairs, but it realizes a weighted explanatory relationship only for pairs with positive $W(v,u)$. Shortcuts between pairs that are already accessible above $\varepsilon$ improve accessibility but are not discoveries in this sense.

A caveat on what these definitions mean. A graph can evaluate reachability, so representation is taken here to mean that two nodes are joined by a path of established relations short enough to carry accessibility above the threshold $\varepsilon$ (any finite path when $\varepsilon=0$). A single new edge therefore creates a route from every node connected to one of its endpoints to every node connected to the other (all the nodes of the two branches when the branches are connected), and the model discounts these routes by their length. Real transfer is more selective: a link between a mathematical technique and a chemical phenomenon does not make every technique available to every phenomenon, because the relations along a path must also compose in a meaningful way (\Cref{rem:proxyrep}). We adopt thresholded accessibility as an operational proxy because it is a criterion that a graph can evaluate and because it yields exact results in the disconnected limit and results with controlled error otherwise. The paper therefore studies discovery within a particular representation of knowledge; it does not claim that all scientific discovery obeys this topology.

The paper makes five contributions. (i) It formalizes discovery and
insight in a weighted knowledge graph, which separates the creation of
accessibility across a remote divide from the shortening of routes that already exist. (ii) It
gives results for the value of links, exact for disconnected branches and with explicit corrections for remote ones: a first link has a
bilinear value in directional relevance and endpoint distance
profiles; links combine through intermediaries, with a hub premium that depends on how pairwise weights overlap and is bounded under a total weight budget (\Cref{cor:hub,prop:hubbudget,rem:hubremote}), and, for disconnected fields, with a path-completion decomposition on a tree of fields; and the value of the
best crosscut between two fields cannot fall as nodes and edges are added to the fields,
which makes timing a property of the fields. (iii) It shows that
rankings of landing points and candidates depend on transferability
and on the distribution of relevance, with sharp regime results in
structured examples. (iv) It shows that the scores of all candidate first links between two fields are given by a single matrix expression, and that candidates can be screened by low-rank reduction of the relevance matrix with a controlled error and by cluster bounds that permit exact pruning. These are exactness and error-bound statements, not complexity guarantees; they are what makes the first-link form usable for ranking candidates at scale. (v) It gives operational constructions of the relevance weights. Contributions (i)--(iii) are the core of the paper; (iv) and (v) connect it to practice. The paper is a formal and structural contribution:
it does not report an empirical evaluation. Basic
properties such as monotonicity and the single-edge update follow
directly from the distance functional; what is new is the weighted,
directional setting with remote, possibly disconnected, branches in which they are
put to work. The corrections for $\varepsilon>0$ are given in \Cref{prop:bridge,prop:first,prop:interremote,prop:ripeeps}. Related work is noted where it bears on specific results
and summarized in the Discussion.

\Cref{sec:crosscuts} defines crosscuts, discovery and insight.
\Cref{sec:model} introduces the relevance weights and the
accessibility functional. \Cref{sec:analyses} analyzes first links,
interactions, timing, the choice of links
(\Cref{sec:choosing}), and screening
(\Cref{sec:screening}). \Cref{sec:examples} works through structured
examples of how rankings depend on transferability and target
weights. \Cref{tab:status} lists the results of \Cref{sec:analyses,sec:examples} by type. \Cref{app:regressionW} gives the operational constructions
of the weights, and the remaining appendices contain proofs and
example data.

\section{Crosscuts}\label{sec:crosscuts}

\begin{definition}[Branch]
A branch is a selected set of nodes, a subtree or substructure of a knowledge
representation, identified by a branching point, a selected cut, or a
conceptual or disciplinary boundary. The decomposition into branches
is chosen to represent the bodies of knowledge whose relation is under
consideration. Branches need not be connected components of the graph, and distinct branches need not be disconnected from one another: they may be joined by routes of any length, and the formal results require only that the routes be long enough for the branches to be remote in the sense of \Cref{def:remote}. Completely disconnected branches, such as distinct connected components, are the limiting case, and each result says whether it is exact there or holds with a correction.
\end{definition}

\begin{definition}[Crosscut]
A crosscut is a newly represented connection or structured
correspondence between two selected branches whose relevant
relationship was not previously represented. The branches need not be
disconnected in the ambient graph; the essential condition is the
absence of the relevant correspondence. A crosscut may add an edge
between disconnected components, add a shortcut between connected
regions, or carry a richer mapping than one edge can express.
\end{definition}

\textbf{Core claim.} A significant class of discoveries can be
modeled as the establishment of previously unrepresented
correspondences between branches of knowledge that make positively
weighted relationships accessible, followed by assessment of their
explanatory consequences. The framework scores the structural opportunity for discovery that a proposed connection creates; it does not model how candidate connections are generated or how a connection is recognized as fruitful.

\begin{definition}[Remote branches]\label{def:remote}
Fix a threshold $\varepsilon\in[0,1)$ and put $L_\varepsilon=\ln(1/\varepsilon)/\ln(1/\rho)$, with $L_0=\infty$. A pair of nodes $(v,u)$ is \emph{$\varepsilon$-unreachable} in $G$ if $\rho^{\dist_G(v,u)}\le\varepsilon$, equivalently if $\dist_G(v,u)\ge L_\varepsilon$; for $\varepsilon=0$ this means that no path joins them. It is \emph{$\varepsilon$-realized} otherwise. Two disjoint branches $A,B$ are \emph{$\varepsilon$-remote} in $G$ if every pair $(v,u)\in B\times A$ is $\varepsilon$-unreachable, that is, if every route between the branches has length at least $L_\varepsilon$. For $\varepsilon=0$ no path joins the branches, as when they lie in distinct components.
\end{definition}

\begin{remark}[Remote branches in a connected graph]\label{rem:remoteconn}
In a connected graph, $\varepsilon$-remote branches with $\varepsilon>0$ are joined by routes of length at least $L_\varepsilon$ that pass through nodes outside $A\cup B$, so the two branches cannot exhaust the vertex set. A crosscut $e=(a,b)$ then also brings $A$ closer to nodes of this intermediate region that lie near $b$, and $B$ closer to those near $a$. These \emph{collateral} gains are exact consequences of \Cref{lem:edgeupdate}, but they are not gains between the two branches, they are not counted as discovery, and they are not small in general. They are collected in the part $\sig_\circ$ of \Cref{sec:analyses}. The discovery value of a crosscut is the part of its significance carried by pairs in $A\times B$ and $B\times A$. The restriction has a reason: the crosscut is a statement about the relation between the two branches, whereas collateral gains depend on how the connecting region happens to be weighted and are not a property of the pair.
\end{remark}

\begin{definition}[Pairwise realization]\label{def:real}
For disjoint branches $A,B$, an ordered pair $(v,u)$ with $v\in B$,
$u\in A$, and $W(v,u)>0$ is a positively weighted explanatory
relation from $A$ to $B$ in the model. It is realized in $G$ when it is $\varepsilon$-realized, $\rho^{\dist_G(v,u)}>\varepsilon$ (for $\varepsilon=0$, when $\dist_G(v,u)<\infty$).
\end{definition}

\begin{remark}[Accessibility is an operational proxy for representation]\label{rem:proxyrep}
In these definitions a relation counts as represented when its endpoints are joined by a path of established relations short enough to carry accessibility above $\varepsilon$ (any finite path when $\varepsilon=0$). This is the model's operational proxy for representation, adopted because it is a criterion that a graph can evaluate; it is not an account of when a scientific relation is known. A path of established relations need not carry the particular explanatory correspondence in question, and a correspondence may be known without being recorded in the graph. \emph{Discovery} and \emph{insight} below are therefore statements about a change in graph accessibility, as the Scope paragraph makes explicit.
\end{remark}

\paragraph{Terminology.} In the formal statements, ``relevance'' and ``explanatory relation'' refer to the operational weight $W$. Whether a positively weighted pair is explanatorily related in the scientific sense is a judgment that the model does not make.

\begin{definition}[Discovery]\label{def:disc}
Fix $\varepsilon\in[0,1)$. A crosscut $\gamma$ between disjoint branches $A$ and $B$ discovers
an explanatory relation from $A$ to $B$ if some pair $(v,u)$, with $v\in B$, $u\in A$ and $W(v,u)>0$, is $\varepsilon$-unreachable in $G$ and $\varepsilon$-realized in $G+\gamma$. The discovery is directional. For $\varepsilon=0$ a pair that was unreachable becomes reachable.
\end{definition}

\begin{definition}[Insight]\label{def:insight}
A discovery from $A$ to $B$ is an \emph{insight} if $A$ and $B$ are
$\varepsilon$-remote in $G$ and $\gamma$ is a single edge joining them.
\end{definition}
Here \emph{structural first link} names the topological event, a single edge joining two remote branches; the
term \emph{insight} is reserved for a first link that also lifts at
least one positive-weight ordered pair out of the $\varepsilon$-unreachable set. This is a technical use of the
term, not a claim that all scientific insights have this form. It
applies to paradigm cases in which the first connection between
previously remote branches makes a positively weighted relation
available.

\begin{lemma}[Single-edge criterion]\label{lem:crit}
Let $A,B$ be $\varepsilon$-remote in $G$ and let $e=(a,b)$ with $a\in A$, $b\in B$. A pair $(x,y)$ with $x\in A$, $y\in B$ (in either order) is $\varepsilon$-realized in $G+e$ if and only if $1+\dist_G(x,a)+\dist_G(b,y)<L_\varepsilon$. Hence $e$ is an insight from $A$ to $B$ if and only if some pair with $W>0$ satisfies this inequality.
\end{lemma}
\begin{proof}
By \Cref{lem:edgeupdate} the accessibility of the pair in $G+e$ is the maximum of its old value, which is at most $\varepsilon$; the new route $\rho^{1+\dist_G(x,a)+\dist_G(b,y)}$; and the reversed route $\rho^{1+\dist_G(x,b)+\dist_G(a,y)}$. Remoteness gives $\dist_G(x,b)\ge L_\varepsilon$ and $\dist_G(a,y)\ge L_\varepsilon$, so the reversed route is at most $\rho\varepsilon^2\le\varepsilon$. The maximum exceeds $\varepsilon$ if and only if the new route does, that is, if and only if its exponent is less than $L_\varepsilon$ (for $\varepsilon=0$, if and only if both distances are finite).
\end{proof}

\paragraph{Scope.} Under these definitions discovery concerns a previously unrealized positive-weight explanatory
relation that becomes accessible. If the pair was already $\varepsilon$-realized, shortening its route can increase accessibility and significance but does not constitute discovery in this formal sense. The classification depends on $\varepsilon$ and changes discontinuously with it, while the value $\sig$ does not (\Cref{rem:detour}). The threshold is a modeling choice. The value $\varepsilon=0$ is the strict reading, in which any route however long counts as prior representation, and it is the exactly solvable limit. A knowledge graph in use is typically connected, so under the strict reading almost nothing would count as a discovery; the operational reading is $\varepsilon>0$, and $\varepsilon$ is also the single parameter that controls how much of the exact theory survives (\Cref{prop:bridge}). The present model treats one mechanism of discovery: a crosscut that lifts a positively weighted pair out of the $\varepsilon$-unreachable set. Other consequences of crosscuts, including shortcuts between pairs that are already $\varepsilon$-realized, appear as accessibility gains; they are not discoveries under the present definition. A ranking restricted to discoveries can change discontinuously as $\varepsilon$ varies, even though the value of each candidate does not.

\textbf{Proposal, consequence, validation.} A crosscut $\gamma$ is first
a proposal. Its consequences are the constructions $\mathcal C(\gamma)$
it licenses and the questions $\Delta\mathcal Q(\gamma)$ it makes
formulable or tractable:
\[
\gamma\longrightarrow\mathcal C(\gamma)\longrightarrow
\Delta\mathcal Q(\gamma).
\]
Validation of these links is a separate operation. Keeping these apart allows a proposal to be
fruitful while it is being tested, and it keeps the conditions for
recognizing a correspondence from being confused with the conditions
for validating it.

The constructions $\mathcal C(\gamma)$ and the questions $\Delta\mathcal Q(\gamma)$ are not specified by the model, which scores only the structural opportunity. As an example, a link between a statistical formalism in $A$ and a measurement problem in $B$ licenses the application of that formalism to the measurements ($\mathcal C(\gamma)$) and makes questions about those measurements formulable that were not before ($\Delta\mathcal Q(\gamma)$). In the regression construction of \Cref{sec:model}, an empirical counterpart of validation would be the out-of-sample incremental predictive gain of the transferred variables on held-out units; this is a test of $W$ and not part of the graph model. We leave the operational definition of $\mathcal C$ and $\Delta\mathcal Q$ open. 

\section{Pairwise relevance weights}\label{sec:model}

Let $G=(V,E)$ be a finite undirected knowledge graph whose nodes
represent concepts, phenomena, methods, bodies of results, or other
units of knowledge, and whose edges represent established relations.
Graph connectivity is therefore symmetric; directionality enters
through the pairwise relevance weights, not through the edges. A
crosscut is a proposed edge or set of edges $J$ that connects parts
of the graph.

The central quantity is a nonnegative, generally directional weight
$W(v,u)$ representing an operational relevance score for the potential
transfer of information associated with source $u$ to target $v$. We do not require
$W(v,u)=W(u,v)$, nor do we require nodes to share common types of explanatory variables. Relevance here is operational and predictive: it indicates the potential for explanatory transfer and does not by itself validate an explanation.

For $0<\rho<1$, define graph accessibility by
\begin{equation}\label{eq:accessibility}
F(G)=\sum_{v,u\in V}W(v,u)\rho^{\dist_G(v,u)},
\qquad \rho^\infty=0.
\end{equation}
Self-pairs carry no weight, $W(v,v)=0$. For a proposed crosscut set $J$, its gain is
\begin{equation}\label{eq:significance}
\Delta F(J\mid G)=F(G+J)-F(G).
\end{equation}
We also write $\sig(J\mid G)=\Delta F(J\mid G)$ and call it the \emph{significance} of $J$; $\sig(e\mid G)$ is shorthand for a single edge, $J=\{e\}$. The symbol $\sig$ is used from here on; $\Delta F$ appears in these defining equations and where the difference itself is the point. Because adding edges cannot increase graph distances and the weights are
nonnegative, this gain is nonnegative. Its pairwise form is
\begin{equation}\label{eq:pairwise-gain}
\Delta F(J\mid G)=\sum_{v,u}W(v,u)
\left[\rho^{\dist_{G+J}(v,u)}-\rho^{\dist_G(v,u)}\right].
\end{equation}
Thus the value of a crosscut separates into the explanatory relevance of each ordered pair and the geometric effect of shortening its route.

\paragraph{Reading $F$.} $F(G)$ is a relevance-weighted count of reachable pairs, discounted by distance: each ordered pair contributes its relevance $W(v,u)$ times its accessibility $\rho^{\dist_G(v,u)}\in[0,1]$. It carries the units of $W$ (for the regression weights below, a fraction of target variance, so $F$ sums such fractions over pairs) and is not normalized by the number of pairs. It is used as a potential for comparing crosscuts on one graph with fixed weights, so only differences $\Delta F$ matter. Comparing $F$ across graphs requires a common vertex universe and a common scale for $W$, and no absolute meaning, such as a degree of explanatory integration, is claimed for its value.

The weight $W$ can be defined in different ways. One construction is a regression-based operational score of
pairwise predictive relevance. For a target response $Y_v$, its own
predictors $X_v$, and candidate source predictors $X_u$, compare the
prediction error using $X_v$ alone with that using $(X_v,X_u)$. See Figure~\ref{fig:tree}b.
One possible normalized weight is
\begin{equation}\label{eq:W-regression}
W(v,u)=\frac{Q_v(X_v)-Q_v(X_v,X_u)}
{\operatorname{Var}(Y_v)}.
\end{equation}
Here $Q_v(S)$ is the minimized squared prediction error for predictor
set $S$. The weight is the fraction of total response variance associated
with the incremental predictive gain from the source variables beyond
the target's own predictors. Ordinary least squares with nested
predictor sets ensures a nonnegative in-sample gain. In the population
definition, $Q_v$ is prediction risk; sample residual sums of squares
are estimators of that risk, not the same quantity. The variables are associated
with nodes for purposes of this pairwise evaluation; regression
models need not be intrinsic graph objects, and variables need not
have common meanings across nodes. For a scalar response and the present normalization, $W(v,u)$ is equivalent to the incremental change in $R^2$ upon introducing $X_u$ into the baseline model containing $X_v$. An alternative normalization by the baseline residual error, rather than the total variance of $Y_v$, would measure the relative reduction in unexplained variance and may be more appropriate when the objective is to quantify the extent to which a new connection closes the remaining explanatory gap.

For a vector response $Y_v\in\mathbb R^{m}$, the scalar ratio is replaced by the mean incremental $R^2$ of the whitened response,
$W(v,u)=\frac1m\operatorname{tr}\bigl[\Sigma_Y^{-1}(\Sigma_{\mathrm{red}}-\Sigma_{\mathrm{full}})\bigr]$, where $\Sigma_{\mathrm{red}}$ and $\Sigma_{\mathrm{full}}$ are the residual covariance matrices without and with $X_u$. It reduces to \eqref{eq:W-regression} for $m=1$, lies in $[0,1]$, and is unchanged by nonsingular linear transformations of $Y_v$ (\Cref{def:Wvec,prop:Wvec}). For a categorical response modeled by logistic regression, $W(v,u)$ is the incremental McFadden gain: the reduction in log-loss from adding $X_u$, as a fraction of the null log-loss (\Cref{def:Wcat,prop:Wcat}). McFadden values are typically lower than linear $R^2$, so categorical and continuous targets should not be combined in one ranking without calibration (\Cref{rem:catscale}).

When many source nodes are screened, the raw in-sample gain is
biased upward even for uninformative sources. The bias grows with
source dimension and can accumulate across the graph, distorting
crosscut rankings. We formulate proposed bias-aware procedures: signed
noncentrality and likelihood corrections, pooled empirical-Bayes
shrinkage across scalar-response pairs, and conservative
lower-confidence weights. These procedures address different
estimation tasks, but their comparative performance for crosscut
ranking has not been evaluated here in a simulation study or an
application. They should therefore be regarded as proposed estimation
methods rather than as a demonstrated ranking pipeline. The noncentral-$F$
inversion gives an exact lower bound for the scalar noncentrality
parameter; a lower bound for the resulting weight additionally
requires that the target-specific baseline fraction be known or
bounded below. For vector and categorical responses the interval
statements are asymptotic.
The assumptions and formulas for these procedures are given in
\Cref{app:regressionW}. The vector-response construction in
\Cref{sec:mmlr} generalizes the scalar regression weight
\eqref{eq:W-regression} to multivariate multiple linear regression.

These procedures serve three distinct tasks. \emph{Estimating} the significance of a candidate uses point estimates of $W$ (the signed or empirical-Bayes estimators); the result estimates $\sig$ and carries no guarantee of lying below it. \emph{Guaranteeing a minimum value} uses coordinatewise lower confidence bounds $W_L\le W$, for which $\sig_{W_L}\le\sig_W$ (\Cref{prop:cert}). \emph{Certifying} that one candidate outranks another uses a confidence box for $W$ and the sign condition of \Cref{cor:box}, and is conditional on the validity of the bounds. A ranking by point estimates can be sensible without being certified, and a certified ranking can be conservative, so the three should not be reported interchangeably.

Importantly, the functional decomposes over targets:
\[
F(G)=\sum_v F_v(G),\qquad
F_v(G)=\sum_u W(v,u)\rho^{\dist_G(v,u)}.
\]
It can therefore be evaluated for a single target node $v$ without
requiring the entire graph to be assembled in advance. This permits
incremental evaluation through partial sums as the graph is expanded.
For a single target, the data-driven construction of $W(v,u)$ requires
only the response data for $Y_v$ and the associated explanatory
variables, rather than datasets for all nodes in the graph. The
explanatory domain of $v$ can thus be expanded locally, with the
corresponding contributions evaluated and accumulated as additional
nodes and connections are incorporated. This provides a natural
computational strategy for large scientific graphs, in which selected
subgraphs can be evaluated without global reconstruction at each step.
However, evaluating $F$ on a restricted subgraph need not yield the
same value as the contribution of that subgraph within the full graph,
since graph-dependent quantities such as distances may change upon
restriction.

In our regression example, when the approach is used to search for a
crosscut from a particular node, one can expand the target's explanatory
domain locally and consolidate selected source variables into composite
nodes. For a target $v$, collect predictor blocks $X_u$ within a distance
neighborhood $\mathcal N(v)$ and fit them jointly using a
ridge-regularized regression with distance-dependent penalties:
\[
\widehat{\boldsymbol{\beta}}_v
=\arg\min_{(\beta_u)_{u\in\mathcal N(v)}}
\left\{
\sum_{i=1}^{n}
\left(Y_{v,i}-\sum_{u\in\mathcal N(v)}
X_{u,i}^{\mathsf T}\beta_u\right)^2
+\mu\sum_{u\in\mathcal N(v)}\rho^{-2d(v,u)}\|\beta_u\|_2^2
\right\}.
\]
Here $i$ indexes the common observational units, each $X_{u,i}$ is the
predictor block associated with source node $u$, and $\mu>0$ controls
regularization. The distance-dependent penalty is stronger for more
distant source blocks, so their coefficients are shrunk more strongly.
Setting $\mu=0$ recovers ordinary joint least squares and removes this
distance preference. Variables providing meaningful explanatory
contributions can then be consolidated, together with their associated
data and provenance, into a composite node representing the explanatory
structure. This composite node can subsequently be evaluated as a
single entity in pairwise crosscut analysis. This consolidation is operational rather than intrinsic to the model: its purpose is to construct a tractable representation of explanatory structure while retaining the ability to trace the composite node to its constituent variables. The joint fit serves only to select and consolidate source variables within the target's own field. It does not define $W$: the weights entering $F$ remain the pairwise, graph-independent scores, so that distance attenuation is applied once, through $\rho^{\dist}$, and (W2) is respected.

Importantly, there are also simpler realizations. Three data-free choices are available. \emph{Type compatibility} sets $W(v,u)=1$ if the output type or formalism of the source $u$ matches the input type of the target $v$, as read from ontology annotations, and $0$ otherwise. \emph{Description similarity} sets $W(v,u)$ to the cosine similarity, clipped at zero, of vector representations of the two node descriptions, such as text embeddings or term frequency--inverse document frequency (TF-IDF) vectors, in which a word receives a large entry if it is frequent in a description and rare across descriptions; this score is symmetric, so it cannot represent a one-way discovery. \emph{Conditional co-occurrence} sets $W(v,u)=P(v\text{ mentioned}\mid u\text{ mentioned})$ over a corpus, which is directional because the conditional is asymmetric. Such scores rank plausible connections and do not demonstrate predictive gains; the formulas and the treatment of uncertainty are given in \Cref{sec:proxy}.

The weights therefore come in two operational forms. The regression-based weights require the response of the target and the predictors of the source to be observed on common units. This is possible in some settings. Across distant fields, existing data often lack common units, but a system that can act on the world may create them, by running the measurement, experiment or simulation that puts the source predictors and the target response on the same units, at a cost that enters the staged use described below. Where common units cannot be obtained at acceptable cost, or the source variable cannot be instantiated on the target system at all, the weights are proxies (type compatibility, description similarity, conditional co-occurrence, or elicited judgments), which score plausibility and not predictive gain, and which must be put on a commensurable scale before being combined with measured weights. The structural results hold for either form. What differs is what a ranking means: with regression weights it is a ranking by modeled predictive relevance, and with proxy weights it is conditional on the proxy. A ranking by proxy weights is therefore a ranking of plausible connections, and it should not be read as a prediction of explanatory gain until regression weights or other evidence support it. The two forms are intended for staged use: proxies to generate and screen candidates, regression weights on the shortlist where data permit, and joint explanatory analysis for those that remain (\Cref{sec:proxy}).

Our regression construction measures incremental predictive gain;
it is an operational relevance score for potential explanatory
transfer, not a measure of established explanatory validity. Confounding,
mediation, and redundancy among predictors can make pairwise predictive
gain diverge from the contribution one would assign after a joint
scientific analysis. The construction therefore supplies one way to
estimate $W$, not a validation of the resulting explanatory claims.
Its asymmetry is nevertheless important: the source variables are
added to a target-specific baseline, so in general
$W(v,u)\ne W(u,v)$. This directionality is appropriate when a method
or body of results can inform a target without the reverse relation
holding to the same degree. It is retained in the directional split
of \Cref{eq:directional}, where $\sig_{A\to B}$ and
$\sig_{B\to A}$ have distinct meanings. The graph results themselves
require only the stated nonnegative fixed weights, so independently
justified constructions of $W$ are equally compatible with them.

The graph-theoretic results below are statements for fixed
nonnegative population weights, or for fixed nonnegative proxy weights
satisfying the same assumptions; they do not depend on a particular
statistical construction of $W$. Signed point estimates are different:
substituting them into $F$ and $\sig$ is algebraically possible, but
the resulting estimated functional need not be monotone or nonnegative,
and results that require nonnegative weights do not automatically
apply. Rankings computed from signed estimates are estimates of the
population ranking, not rankings guaranteed to inherit the structural
theorems. Certified significance and robust-ranking claims require
valid coordinatewise bounds on the nonnegative weights being ranked.
For comparisons involving growth, take the vertices to belong to a
common underlying universe on which $W$ is defined once and for all; a
graph state selects the vertices and edges currently present.
They are therefore intended as tools for searching for explanatory
crosscuts: identifying candidate links, comparing accessibility
gains, and analyzing when links are redundant, complementary, or
especially consequential. The resulting rankings guide exploration;
they are not substitutes for subsequent joint explanatory analysis.

\begin{lemma}[Monotonicity]\label{lem:mono}
For every crosscut set $J$, $\sig(J\mid G)\ge0$.
\end{lemma}
This follows because adding edges cannot increase graph distances and
$W(v,u)$ is nonnegative.

\begin{lemma}[Span form]\label{lem:span}
If a pair's distance falls from $d$ to $d'<d$, its contribution to
the gain is $W(v,u)\rho^{d'}(1-\rho^{d-d'})$. It increases with the
span $d-d'$ and decreases with the new distance $d'$.
\end{lemma}
The exponential kernel is a working choice. It represents
constant per-step attenuation: each additional edge multiplies accessibility by the same factor $\rho$. Exponentially decaying closeness is established \cite{dangalchev}, and with $W$ playing the role of demand the functional $F$ has the form of the gravity-type accessibility of transport geography, $A_i=\sum_jO_jf(d_{ij})$, for which $f(d)=e^{-\beta d}$ is a standard choice \cite{hansen}; here pairwise, directional weights replace destination opportunities. Related measures sum discounted contributions over all paths rather than using the shortest one (the Katz index \cite{katz}), or use other decay kernels, such as the harmonic form $\sum 1/d$ \cite{marchiori}. Only the exponential kernel is used for the results below. Two facts do not depend on it: monotonicity under edge addition, and the single-edge update, in which the new accessibility is the maximum of the old route and the two new routes, need only that the kernel be nonincreasing (\Cref{lem:mono,lem:edgeupdate}). Everything else uses the product rule $\rho^{d_1+d_2}=\rho^{d_1}\rho^{d_2}$: the bilinear first-link form, the interaction and hub results, the bounds for remote branches (\Cref{prop:first,prop:bridge,prop:interremote}), the placement thresholds and the regime polynomials (\Cref{prop:inter,cor:hub,prop:threshold,thm:four,prop:nonuni}). The tree path-completion representation for disconnected fields uses only the path structure and nonnegative pair weights (\Cref{thm:tree}). 

\section{Graph-theoretic analyses}\label{sec:analyses}

This section moves from what a first link is worth to what links do together and when they become worthwhile. Its central results are the first-link form (\Cref{prop:bridge}), the interaction and substitution results (\Cref{prop:inter,prop:interremote,prop:modular}) and monotone ripeness (\Cref{prop:ripe,prop:ripeeps}). The tree-of-fields theorem (\Cref{thm:tree}, appendix, disconnected fields) and the placement and screening results (\Cref{lem:placement,lem:table,prop:lowrank,prop:clusters}) are supporting developments, and routine facts are stated as lemmas. Monotonicity holds for any nonincreasing kernel, and so does ripeness for disconnected fields (\Cref{prop:ripe}), whereas the first-link form, the interaction results, the bounds for remote branches and the screening use the multiplicative structure of the exponential. 

\Cref{tab:status} lists the results of this section and of \Cref{sec:examples} by type.

\begin{table}[h]
\centering
\small
\renewcommand{\arraystretch}{1.25}
\begin{tabular}{@{}p{0.27\linewidth}p{0.68\linewidth}@{}}
\hline
Type & Results \\
\hline
Elementary properties of the functional & \Cref{lem:mono,lem:span,lem:edgeupdate,lem:limits}; \Cref{lem:crit,prop:insight} \\
Main structural results & \Cref{prop:first,prop:bridge,prop:inter,prop:interremote,prop:hubbudget,prop:modular}; \Cref{cor:hub,rem:hubremote}; \Cref{thm:tree} (appendix); \Cref{ex:select}; \Cref{prop:ripe,prop:ripeeps} (monotonicity is elementary; the timing reading is the contribution); \Cref{prop:threshold,prop:nonuni}; \Cref{thm:four} \\
Special cases & \Cref{lem:placement,rem:placeremote} (the single-column case of \Cref{prop:bridge}); \Cref{lem:leaf} \\
Computational methods & \Cref{lem:table,prop:lowrank,prop:clusters}; \Cref{rem:majorant,rem:horizon,rem:remotescreen}; estimators (E1)--(E5) of \Cref{app:regressionW} \\
\hline
\end{tabular}
\caption{Organization of the results of \Cref{sec:analyses,sec:examples}.}\label{tab:status}
\end{table}

\paragraph{Exactness for remote branches.} The results fall into three groups. Exact in any graph, remote or not: \Cref{lem:mono,lem:span,lem:edgeupdate}, the low-rank and cluster bounds for the new-route value (\Cref{prop:lowrank,prop:clusters}), and the monotonicity of the new-route value under growth (\Cref{prop:ripeeps}(i)). Exact for disconnected branches and carried to remote branches with additive corrections of order $\varepsilon$ times the relevance across the divide: the first-link form (\Cref{prop:bridge}), first and second links (\Cref{prop:first}), interaction through an intermediary (\Cref{prop:inter,prop:interremote}), hubs (\Cref{cor:hub,prop:hubbudget,rem:hubremote}), ripeness (\Cref{prop:ripe,prop:ripeeps}) and placement (\Cref{lem:placement,rem:placeremote}). Stated for disconnected fields only: the path-completion representation on a tree of fields (\Cref{thm:tree}). The regime results of \Cref{sec:examples} are statements about the new-route value; for the cross significance their thresholds move by an amount of order $\varepsilon$ (\Cref{rem:placeremote}).

\subsection{Direction: importation and reciprocity}

For a set $J$ of edges joining two $\varepsilon$-remote branches $A$ and $B$, split
the cross-branch significance by direction:
\begin{equation}\label{eq:directional}
\sig_{A\to B}(J\mid G)=
\sum_{v\in B,\,u\in A}W(v,u)
\left[\rho^{\dist_{G+J}(v,u)}-\rho^{\dist_G(v,u)}\right],
\end{equation}
and define $\sig_{B\to A}$ in the same way with $A$ and $B$ interchanged. The old terms are at most $\varepsilon$, and they vanish for $\varepsilon=0$ (with $\rho^\infty=0$). These sums separate the explanatory
relevance directed from one branch to the other. Write
$\Omega_{BA}=W_{B,A}+W_{A,B}^{\mathsf T}$ for the relevance across the divide with both directions combined (the blocks are defined in \Cref{sec:firstlink}), and $\|\Omega_{BA}\|_1=\sum_{v\in B,u\in A}[W(v,u)+W(u,v)]$ for the sum of its entries. This total cross relevance sets the scale of every $\varepsilon$-correction below. If the weights are symmetric across the divide, $W(u,v)=W(v,u)$, the two directional values are equal and the split carries no information beyond a factor of two; it is informative to the extent that the weights are asymmetric.

A crosscut is a \emph{one-way discovery} when it makes positive
weight in one direction reachable and none in the reverse direction;
it is \emph{reciprocal} when it does so in both directions. The
directional scores quantify the two effects, and their ratio, when
defined, measures the asymmetry of the proposed connection.

\emph{Scholium.} A connection can be strongly directional:
the pairwise weights from $A$ to $B$ may be substantial while those
from $B$ to $A$ are zero or small. The model reports the two directions
separately, so one link can be a large discovery from $A$ to $B$ and
nothing from $B$ to $A$. In the interaction formula of \Cref{prop:inter} the two weight terms $W(v,u)$ and $W(u,v)$ are exactly the two directional interactions, so reciprocal links reinforce each other in both directions.

\subsection{Sequencing: the first link and the second}

Let $A,B$ be $\varepsilon$-remote in $G$. Split the significance of a set $J$ of edges into a \emph{cross part}
\begin{equation}\label{eq:cross-part}
\sig_\times(J)=\sig_{A\to B}(J\mid G)+\sig_{B\to A}(J\mid G),
\end{equation}
carried by the pairs in $B\times A$ and $A\times B$, and a \emph{collateral part}
\begin{equation}\label{eq:within-part}
\sig_\circ(J)=\sig(J\mid G)-\sig_\times(J)\ \ge 0,
\end{equation}
carried by all other pairs: pairs inside $A$ or inside $B$, and pairs involving nodes outside $A\cup B$. Both parts are nonnegative because each pair's gain is (\Cref{lem:mono}). The discovery value of a crosscut is $\sig_\times$. When $A$ and $B$ are distinct components of $G$ and $J$ is a single edge, $\sig_\circ=0$ (\Cref{prop:first}); for $\varepsilon>0$ it need not vanish (\Cref{rem:remoteconn}).

\begin{proposition}[First and second link]\label{prop:first}
Let $A,B$ be $\varepsilon$-remote in $G$, and let $e=(a,b)$ and $e'=(a',b')$ be edges with $a,a'\in A$ and $b,b'\in B$. For $x\in A$, $y\in B$ put $o=\rho^{\dist_G(x,y)}\le\varepsilon$ and $n_e=\rho^{1+\dist_G(x,a)+\dist_G(b,y)}$.
\begin{enumerate}[label=(\alph*),leftmargin=2em]
\item In $G+e$ the accessibility of the cross pair $(x,y)$ is $\max\{o,\,n_e,\,n_e'\}$, where the reversed route satisfies $n_e'\le\rho\varepsilon^2$. For $\varepsilon=0$ the accessibility is exactly $0$ before any connecting edge and exactly $n_e$ after one, which is strictly positive when both distances are finite.
\item In $G+\{e,e'\}$ the accessibility of a cross pair is $\max\{o,n_e,n_{e'},\zeta\}$ with $\zeta\le\rho\varepsilon$ collecting all remaining routes. Hence
\[
\sig_\times(\{e,e'\})-\sig_\times(\{e\})\ \le\ \sig_\times(\{e'\})+\rho\varepsilon\|\Omega_{BA}\|_1,
\]
and if $e^*$ maximizes $\sig_\times$ among single connecting edges, then for every $e$ the added cross value of a second link satisfies $\sig_\times(\{e^*,e\})-\sig_\times(\{e^*\})\le\sig_\times(\{e\})+\rho\varepsilon\|\Omega_{BA}\|_1\le\sig_\times(\{e^*\})+\rho\varepsilon\|\Omega_{BA}\|_1$. For $\varepsilon=0$ the correction vanishes.
\item A pair $(v,u)$ inside $A$ or inside $B$ gains at most $\rho\varepsilon$ from a single edge $e$; the gain is exactly $0$ for $\varepsilon=0$. With two edges the route $u\to a\to b\rightsquigarrow b'\to a'\to v$ (inside $A$, with $b\rightsquigarrow b'$ taken in $B$) has accessibility $\rho^{2+\dist(u,a)+\dist(b,b')+\dist(a',v)}$, which is not small when $b$ and $b'$ are close in $B$ and $u$, $v$ are close to $a$, $a'$.
\end{enumerate}
\end{proposition}
\begin{proof}
(a) Every simple path in $G+e$ between $x\in A$ and $y\in B$ avoids $e$, giving $o$, or uses $e$ once. Traversed from $a$ to $b$ it has length at least $1+\dist_G(x,a)+\dist_G(b,y)$. Traversed from $b$ to $a$ it contains $G$-segments from $x$ to $b$ and from $a$ to $y$, each between the branches and so of length at least $L_\varepsilon$, which gives $n_e'\le\rho^{1+2L_\varepsilon}=\rho\varepsilon^2$. (b) A simple path in $G+\{e,e'\}$ that uses both edges has the form $P_0f_1P_1f_2P_2$ with $f_i\in\{e,e'\}$ and $P_i$ paths of $G$. In every arrangement other than the two natural ones through a single edge, one of the segments $P_i$ joins a node of $A$ to a node of $B$ and so has length at least $L_\varepsilon$; the path therefore has length at least $L_\varepsilon+2$ and accessibility at most $\rho^2\varepsilon$. Together with the reversed single-edge routes, all routes other than $o,n_e,n_{e'}$ have accessibility at most $\rho\varepsilon$. Write $M=\max\{o,n_e,n_e'\}$ for the accessibility after $e$ alone and $M_2$ for that after both. Then $M_2-M\le(n_{e'}-o)_++\rho\varepsilon$, and $(n_{e'}-o)_+$ is at most the gain of $e'$ alone. Multiplying by $W$ and summing over cross pairs gives the first inequality; the second follows by taking $e^*$ and $e$ in the roles of $e$ and $e'$ and using $\sig_\times(\{e\})\le\sig_\times(\{e^*\})$. (c) For $v,u\in A$ the new routes are $\rho^{1+\dist(u,a)+\dist(b,v)}$ and its reversal, each at most $\rho\cdot\rho^{\dist_G(b,v)}\le\rho\varepsilon$ because $b\in B$, $v\in A$ are $\varepsilon$-unreachable. The two-edge route is the one that uses both edges in the natural directions.
\end{proof}

\emph{Scholium.} The first link between two remote fields is the event that lifts every cross-pair from accessibility at most $\varepsilon$ to a value set by the route through the link; for disconnected fields, from nothing to something. It is a weighted discovery only for the pairs carrying positive relevance weight, and only for those whose route through the link is short enough to exceed $\varepsilon$ (\Cref{lem:crit}). After the first link, further cross-field links add at most what they would have added alone, up to $\rho\varepsilon\|\Omega_{BA}\|_1$. A second link's distinctive effect is different in kind: by closing a cycle through the other field it can shorten distances within either field by amounts that a single link cannot produce, reorganizing one or both from within (\Cref{prop:first}(c)).

\begin{proposition}[Support at a first link]\label{prop:insight}
Let $A,B$ be $\varepsilon$-remote in $G$ and let $e$ join them.
\begin{enumerate}[label=(\alph*),leftmargin=2em]
\item Every pair of $A\times B$ is $\varepsilon$-unreachable in $G$, and it becomes $\varepsilon$-realized in $G+e$ exactly when the inequality of \Cref{lem:crit} holds. The weighted contribution of a pair is positive precisely when $W>0$ and its route through $e$ beats its old route.
\item If a pair $(v,u)$ is already $\varepsilon$-realized in $G$, no added edge can make it a discovery: an added edge can change its accessibility but not its classification. In particular, if $A$ and $B$ are joined by a route of length less than $L_\varepsilon$, no crosscut between them discovers the pair that route serves; for $\varepsilon=0$, a pair already joined by any path cannot be discovered.
\end{enumerate}
Thus a first link between remote branches always creates new routes, but it is a weighted discovery only if at least one newly accessible ordered pair has positive weight. It is an insight precisely when that weighted discovery is accomplished by a single first link.
\end{proposition}
Part (a) is \Cref{lem:crit} together with the observation that the gain of a pair is the amount by which the new route exceeds the old one. Part (b) is the definition: discovery requires the pair to be $\varepsilon$-unreachable before the crosscut. This is where the present setting departs from the shortcut-selection literature, which assumes a connected graph \cite{parotsidis,figiel}: with the convention $\rho^\infty=0$, the creation of accessibility across a remote divide is itself analyzable.

\begin{remark}[Sensitivity to long detours]\label{rem:detour}
The labels first link, discovery and insight depend on the threshold $\varepsilon$ and are discontinuous in it: a pair whose pre-existing route has accessibility just above $\varepsilon$ cannot be discovered, and one just below can. The value of a link is not discontinuous. By \Cref{lem:span}, a link that takes a pair from distance $L$ to $d'$ contributes $W(v,u)\rho^{d'}(1-\rho^{L-d'})$, which tends to the first-link contribution $W(v,u)\rho^{d'}$ as $L\to\infty$. \Cref{prop:bridge} makes this quantitative for a whole pair of branches: the first-link form holds with an error of at most $\ceps\|\Omega_{BA}\|_1$, where $\ceps\le2\varepsilon$, and is exact for $\varepsilon=0$. The exact first-link algebra is therefore the $\varepsilon\to0$ limit of statements that hold for any sufficiently remote pair of branches, connected or not. The results below are stated in that form, or flagged as stated for $\varepsilon=0$ only.
\end{remark}

\subsection{Algebra of the first link}\label{sec:firstlink}

The directional split \eqref{eq:directional} has a bilinear leading form when the crosscut joins two remote branches. Recall that
$W(v,u)$ is the relevance of source $u$ to target $v$, so the first
index is the target and the second the source. For disjoint sets
$A,B$ write $W_{B,A}$ for the $|B|\times|A|$ block with entries
$(W_{B,A})_{v,u}=W(v,u)$, $v\in B$, $u\in A$, and $W_{A,B}$ for the
oppositely directed block with entries $(W_{A,B})_{u,v}=W(u,v)$.
These are two independent directional blocks of $W$; in general
$W_{A,B}\neq W_{B,A}^{\mathsf T}$. They coincide only when
$W(u,v)=W(v,u)$ for every $u\in A$ and $v\in B$.

\begin{proposition}[First link between remote branches]\label{prop:bridge}
Let $A,B$ be $\varepsilon$-remote in $G$, let $e=(a,b)$ with
$a\in A$, $b\in B$, and put
$\mathbf k_a^{(A)}(u)=\rho^{\dist_G(a,u)}$ for $u\in A$ and
$\mathbf k_b^{(B)}(v)=\rho^{\dist_G(b,v)}$ for $v\in B$. Define the \emph{new-route value}
\begin{equation}\label{eq:bridge}
\sigt(e)=\rho\Big[
(\mathbf k_b^{(B)})^{\mathsf T}W_{B,A}\,\mathbf k_a^{(A)}
+(\mathbf k_a^{(A)})^{\mathsf T}W_{A,B}\,\mathbf k_b^{(B)}\Big]
=\rho\,(\mathbf k_b^{(B)})^{\mathsf T}\Omega_{BA}\,\mathbf k_a^{(A)},
\end{equation}
whose two terms are the new-route values of the two directions. Let $\ceps=\varepsilon(1+\rho\varepsilon)\le2\varepsilon$. Then:
\begin{enumerate}[label=(\roman*),leftmargin=2em]
\item $\displaystyle \sigt(e)-\varepsilon\|\Omega_{BA}\|_1\ \le\ \sig_\times(e\mid G)\ \le\ \sigt(e)+\rho\varepsilon^2\|\Omega_{BA}\|_1,$ and the same holds direction by direction with $\Omega_{BA}$ replaced by $W_{B,A}$ or $W_{A,B}$.
\item $\displaystyle \sig_\times(e\mid G)\ \ge\ \rho\sum_{v\in B,u\in A}\bigl[W(v,u)+W(u,v)\bigr]\bigl(\mathbf k_b^{(B)}(v)\mathbf k_a^{(A)}(u)-\varepsilon/\rho\bigr)_+ .$
\item For $\varepsilon=0$, $\sig_\times(e\mid G)=\sigt(e)$. If in addition $A$ and $B$ are distinct components of $G$, then $\sig_\circ(e)=0$, so $\sig(e\mid G)=\sigt(e)$ and \eqref{eq:bridge} is the exact value of the first link; the profiles are then the within-component profiles.
\item If $\hat e$ maximizes $\sigt$ over the candidate edges between $A$ and $B$, then $\sig_\times(\hat e\mid G)\ge\max_e\sig_\times(e\mid G)-\ceps\|\Omega_{BA}\|_1$.
\end{enumerate}
If a term of \eqref{eq:bridge} is positive and some pair of positive weight satisfies the inequality of \Cref{lem:crit}, $e$ is an insight in the corresponding direction under \Cref{def:insight}. If both terms vanish, $e$ is still a first link structurally, but it is not a discovery or insight under the stated definitions.
\end{proposition}
\begin{proof}
Take a cross pair with $x\in A$, $y\in B$ and put $o=\rho^{\dist_G(x,y)}$, $n=\rho^{1+\dist_G(x,a)+\dist_G(b,y)}=\rho\,\mathbf k_a^{(A)}(x)\mathbf k_b^{(B)}(y)$, $n'=\rho^{1+\dist_G(x,b)+\dist_G(a,y)}$. By \Cref{lem:edgeupdate} the gain of the pair is $(\max\{n,n'\}-o)_+$, whichever of the two orders carries the weight. Remoteness gives $o\le\varepsilon$ and $n'\le\rho\varepsilon^2$. Hence $(n-\varepsilon)_+\le(n-o)_+\le\text{gain}\le\max\{n,n'\}\le n+\rho\varepsilon^2$. Multiplying by $W(v,u)$ or $W(u,v)$ and summing over $B\times A$ gives (ii) and, using $(n-\varepsilon)_+\ge n-\varepsilon$, the left side of (i); the right side of (i) follows from the last inequality. For $\varepsilon=0$ both corrections vanish, which is (iii); if $A$ and $B$ are components, every distance involving another component and every within-component distance is unchanged by a single edge, because a path that leaves a component through $e$ cannot return, so $\sig_\circ(e)=0$. For (iv), $\sig_\times(\hat e)\ge\sigt(\hat e)-\varepsilon\|\Omega_{BA}\|_1\ge\sigt(e^*)-\varepsilon\|\Omega_{BA}\|_1\ge\sig_\times(e^*)-(\varepsilon+\rho\varepsilon^2)\|\Omega_{BA}\|_1$ for a maximizer $e^*$ of $\sig_\times$.
\end{proof}

The error is absolute and the same for every candidate edge, so it can only reorder candidates whose scores differ by less than $\ceps\|\Omega_{BA}\|_1$. It is informative when this quantity is small against the best score, which depends on the relevance across the divide and on $\varepsilon$ and not on the graph. For a finalist list, the exact $\sig_\times$ can be computed from \Cref{lem:edgeupdate}. Where the weights are supported on $A\cup B$ only, the collateral part is also small: a pair inside $A$ or inside $B$ gains at most $\rho\varepsilon$ from a single edge (\Cref{prop:first}(c)), so $\sig_\circ(e)\le\rho\varepsilon\,\|W_{AA}+W_{BB}\|_1$. If instead the intermediate region carries weight, $\sig_\circ$ is not small, and the total $\sig(e\mid G)$ must be computed from \Cref{lem:edgeupdate}.

For a general edge the new route competes with the old one, and the
update is a maximum rather than a sum.

\begin{lemma}[Single-edge update]\label{lem:edgeupdate}
For any graph $G$ and any edge $e=(a,b)\notin E(G)$, and for all
$u,v\in V$,
\begin{equation}\label{eq:edgeupdate}
\rho^{\dist_{G+e}(u,v)}
=\max\Bigl\{
\rho^{\dist_G(u,v)},\;
\rho^{1+\dist_G(u,a)+\dist_G(b,v)},\;
\rho^{1+\dist_G(u,b)+\dist_G(a,v)}
\Bigr\},
\end{equation}
with the convention $\rho^\infty=0$; the maximum is taken because $\rho^{d}$ is decreasing in $d$ and a shortest path in $G+e$ uses $e$ at most once. Consequently
\begin{align}
\sig(e\mid G)=\sum_{u,v}W(v,u)\Big[
&\max\big\{
\rho^{\dist_G(u,v)},\notag\\
&\quad \rho^{1+\dist_G(u,a)+\dist_G(b,v)},\notag\\
&\quad \rho^{1+\dist_G(u,b)+\dist_G(a,v)}
\big\}
-\rho^{\dist_G(u,v)}
\Big].\label{eq:edgeupdate-score}
\end{align}
When $a$ and $b$ lie in distinct components, for $u\in A$ and
$v\in B$ the first and third arguments of the maximum vanish, while
the second gives the unique route using the new edge; the reverse
direction (sources in $B$, targets in $A$) is obtained by
interchanging $A$ and $B$, which is why both blocks $W_{B,A}$ and
$W_{A,B}$ appear in \eqref{eq:bridge}.
\end{lemma}

\begin{remark}[The progression]\label{rem:progression}
A first link between remote branches has the bilinear form
\eqref{eq:bridge} up to an error of order $\varepsilon$, and exactly when the branches are disconnected, where no old route competes on the
cross block. A second link through an intermediary again
has a bilinear interaction term, now coupling the two landing-point
profiles (\Cref{prop:inter,prop:interremote} below). A general edge within a connected
region requires the maximum in \eqref{eq:edgeupdate}, because the
new route competes pairwise with the existing shortest route. The
algebraic simplicity of \eqref{eq:bridge} is therefore a structural
property of first connections between remote branches, and not an artifact of the linear
functional; the exact statement is the limit $\varepsilon=0$.
\end{remark}

\begin{remark}[Redundancy]\label{rem:redund}
A link's value depends on which links already exist. Consider a graph
with nodes $a,b,c$, an existing edge $(b,c)$, and pairwise weights
$W(b,a)=W(c,a)=1$, all other weights being zero. For
$e=(a,b)$ and $e'=(a,c)$,
\[
\sig(e'\mid G)=\rho+\rho^2,\qquad
\sig(e'\mid G+e)=\rho-\rho^2.
\]
At $\rho=\tfrac12$, the link $e'$ is worth $0.75$ alone and $0.25$
once $e$ is in place. \Cref{prop:first}(b) is the general statement: a second link adds, across the divide, at most what it would have added alone. Redundancy among discoveries is part of the model.
\end{remark}

\subsection{Interaction: intermediary fields and hubs}

\begin{proposition}[Interaction through an intermediary]\label{prop:inter}
Let $A,H,B$ be disjoint connected components, $e_A=(a,h_1)$ with
$a\in A$, $h_1\in H$, and $e_B=(h_2,b)$ with $h_2\in H$, $b\in B$. Then
\[
\sig(\{e_A,e_B\})=\sig(e_A)+\sig(e_B)+I,
\]
where
\[
I=\sum_{\substack{u\in A\\v\in B}}
\bigl[W(v,u)+W(u,v)\bigr]\,
\rho^{2+d_A(a,u)+d_H(h_1,h_2)+d_B(b,v)}
\ge0.
\]
The interaction is largest when $h_1=h_2$, for fixed outer components
and attachment vertices, and decays geometrically with the distance
between the landing points inside $H$.
\end{proposition}

The only new pairs not already served by either individual link are those running between the two outer components. Indeed, each of $A$ and $B$ is attached to the rest of the graph by a single edge, so a path that enters one of them through its attachment edge must leave through the same edge; hence $e_A$ and $e_B$ shorten no distance inside $A$, $B$ or $H$, nor between $A$ and $H$ or between $B$ and $H$. Their shortest route
uses both links and the segment of $H$ between $h_1$ and $h_2$. The displayed sum accounts for both directions of every such pair, weighted by their original pairwise weights. For fixed outer components and attachment vertices $a$ and $b$, the only factor depending on the landing points is $\rho^{\dist_H(h_1,h_2)}$, so $I=\rho^{\dist_H(h_1,h_2)}I_0$ with $I_0$ independent of $h_1$ and $h_2$. Hence $I$ is largest when $\dist_H(h_1,h_2)=0$ and decays geometrically in $\dist_H(h_1,h_2)$. 

\begin{remark}[Interaction as a bilinear form]\label{rem:interbilinear}
In the setting of \Cref{prop:inter}, with
$\mathbf k_a^{(A)}(u)=\rho^{\dist_A(a,u)}$ for $u\in A$ and
$\mathbf k_b^{(B)}(v)=\rho^{\dist_B(b,v)}$ for $v\in B$, the
interaction term is
\begin{equation}\label{eq:interbilinear}
I=\rho^{2+\dist_H(h_1,h_2)}\Big[
(\mathbf k_b^{(B)})^{\mathsf T}W_{B,A}\,\mathbf k_a^{(A)}
+(\mathbf k_a^{(A)})^{\mathsf T}W_{A,B}\,\mathbf k_b^{(B)}
\Big].
\end{equation}
The two new edges contribute the factor $\rho^2$; the path between
their landing points in $H$ contributes $\rho^{\dist_H(h_1,h_2)}$.
The representation is an identity. The profiles depend only on the attachment vertices $a$ and $b$, so \eqref{eq:interbilinear} shows directly that, for fixed outer components and attachment vertices, $I$ is proportional to $\rho^{\dist_H(h_1,h_2)}$: it is largest when $h_1=h_2$ and decays geometrically in the distance between the landing points.
\end{remark}

\begin{proposition}[Interaction between remote branches]\label{prop:interremote}
Let $A,H,B$ be pairwise $\varepsilon$-remote branches of $G$, let $e_A=(a,h_1)$ and $e_B=(h_2,b)$ with $a\in A$, $h_1,h_2\in H$, $b\in B$, and let $\sig_{\times,AB}$ denote the part of the significance carried by the pairs in $(A\times B)\cup(B\times A)$. Then
\[
\sig_{\times,AB}(\{e_A,e_B\})=\sig_{\times,AB}(e_A)+\sig_{\times,AB}(e_B)+I_\varepsilon,
\qquad
|I_\varepsilon-I|\le 3\varepsilon\|\Omega_{BA}\|_1,
\]
where $I=\rho^{2+\dist_G(h_1,h_2)}\bigl[(\mathbf k_b^{(B)})^{\mathsf T}W_{B,A}\mathbf k_a^{(A)}+(\mathbf k_a^{(A)})^{\mathsf T}W_{A,B}\mathbf k_b^{(B)}\bigr]$ with profiles taken in $G$. For $\varepsilon=0$, $I_\varepsilon=I$ is the interaction of \Cref{prop:inter}. Complementarity of links in series, $I_\varepsilon>0$, therefore holds whenever $I>3\varepsilon\|\Omega_{BA}\|_1$.
\end{proposition}
\begin{proof}
For $x\in A$, $y\in B$ let $r$ be the accessibility of the route through $e_A$, a path of $G$ from $h_1$ to $h_2$, and $e_B$. Every other route in $G+\{e_A,e_B\}$ between them, and every route in $G+e_A$ or $G+e_B$ other than the old ones, contains a segment of $G$ joining two of the pairwise remote branches together with at least one new edge, and so has accessibility at most $\rho\varepsilon$; the old routes have accessibility $o\le\varepsilon$. Hence the gain under both edges is at least $r-\varepsilon$ and at most $r+\rho\varepsilon$, and the gains under either single edge lie in $[0,\rho\varepsilon]$. Subtracting, the pair's contribution to $I_\varepsilon$ lies in $[r-(1+2\rho)\varepsilon,\ r+\rho\varepsilon]$. Summing with the weights gives the statement, since $1+2\rho<3$.
\end{proof}
\begin{corollary}[Hub superadditivity]\label{cor:hub}
Let $H$ be a connected component containing a node $h$, and let
$B_1,\dots,B_n$ be disjoint connected components, with edges
$e_i=(b_i,h)$ and $J=\{e_1,\dots,e_n\}$. Then
\[
\sig(J)=\sum_i\sig(e_i)+
\rho^2\sum_{i\ne j}\sum_{\substack{u\in B_i\\v\in B_j}}
W(v,u)\,
\rho^{d_{B_i}(b_i,u)+d_{B_j}(b_j,v)}.
\]
In particular, if
\[
\sig(e_i)\le M
\]
and, for every ordered pair $(i,j)$ with $i\ne j$,
\[
\sum_{\substack{u\in B_i\\v\in B_j}}
W(v,u)\,
\rho^{d_{B_i}(b_i,u)+d_{B_j}(b_j,v)}
\ge\kappa>0,
\]
then, for fixed $0<\rho<1$ and fixed $\kappa,M>0$ independent of
$n$, whenever $\sum_i\sig(e_i)>0$,
\[
\frac{\sig(J)}{\sum_i\sig(e_i)}
\ge
1+\frac{\rho^2\kappa(n-1)}{M}
\longrightarrow\infty
\qquad(n\to\infty).
\]
\end{corollary}
The hypotheses on $\kappa$ and $M$ are restrictive. Under a total weight budget on the pairwise weights, a coupling bound $\kappa$ independent of $n$ cannot hold for large $n$ (\Cref{prop:hubbudget}), and the corollary should be read as a consequence of pairwise weights that overlap.

There are $n(n-1)$ ordered pairs of distinct outer components. The
ordered sum counts each direction once. Under the stated lower bound
their total interaction is at least
$\rho^2\kappa n(n-1)$, while the sum of individual link values is at
most $nM$. Dividing gives the stated lower bound. The quadratic claim therefore depends on the uniform positive coupling and bounded individual-link assumptions in the corollary.

The assumptions of \Cref{cor:hub} interact with the weight budgets of the regression constructions, and the following statement makes the interaction explicit.

\begin{proposition}[Hub premium under a weight budget]\label{prop:hubbudget}
In the setting of \Cref{cor:hub}, suppose $|B_j|\le s$ for every $j$ and that every target $v\in B_j$ satisfies the budget $\sum_{u\notin B_j}W(v,u)\le\beta$, as in part (iii) of each of \Cref{prop:Wprops,prop:Wvec,prop:Wcat}, with $\beta=1$ (there the budget requires the source blocks to be mutually uncorrelated, and uncorrelated with the target's own predictors, or conditionally independent given them in the categorical case; for overlapping sources it can fail). Then
\[
\sig(J)\le\sum_i\sig(e_i)+\rho^2\beta s\,n .
\]
If in addition $\sig(e_i)\ge c>0$ for every $i$, then $\sig(J)/\sum_i\sig(e_i)\le1+\rho^2\beta s/c$, uniformly in $n$. Moreover, the hypotheses of \Cref{cor:hub} then force $\kappa\le\beta s/(n-1)$, so a coupling bound $\kappa$ independent of $n$ is impossible for large $n$.
\end{proposition}
\begin{proof}
Since $\rho^{d}\le1$, the interaction term of \Cref{cor:hub} is at most $\rho^2\sum_j\sum_{v\in B_j}\sum_{u\notin B_j}W(v,u)\le\rho^2\sum_j|B_j|\beta\le\rho^2\beta s\,n$. The ratio bound follows by dividing by $\sum_i\sig(e_i)\ge cn$. For the last claim, fix $j$ and sum the lower bound in \Cref{cor:hub} over $i\ne j$: $(n-1)\kappa\le\sum_{i\ne j}\sum_{u\in B_i,v\in B_j}W(v,u)\le\sum_{v\in B_j}\sum_{u\notin B_j}W(v,u)\le s\beta$. \qedhere
\end{proof}

\begin{remark}[Hub with remote branches]\label{rem:hubremote}
Let $H,B_1,\dots,B_n$ be pairwise $\varepsilon$-remote branches, $e_i=(b_i,h)$ with $b_i\in B_i$, $h\in H$, and $J=\{e_1,\dots,e_n\}$. Let $\sig_\times$ be the part of the significance carried by pairs between distinct branches, $\sig_\times(e_i)$ the part of the significance of $e_i$ alone carried by $B_i\times H$ and $H\times B_i$, and $\omega_{ij}=\sum_{u\in B_i,v\in B_j}W(v,u)$. Write $\kappa_{ij}=\sum_{u\in B_i,v\in B_j}W(v,u)\rho^{\dist_G(b_i,u)+\dist_G(b_j,v)}$ for the coupling of \Cref{cor:hub} with distances of $G$. Then
\[
\sig_\times(J)\ \ge\ \sum_i\sig_\times(e_i)+\sum_{i\ne j}\bigl(\rho^2\kappa_{ij}-\varepsilon\,\omega_{ij}\bigr).
\]
Consequently, if $\sig_\times(e_i)\le M$ for all $i$ and not all vanish, $\kappa_{ij}\ge\kappa$ and $\omega_{ij}\le\bar\omega$ for all $i\ne j$, and $\rho^2\kappa\ge\varepsilon\bar\omega$, then
\[
\frac{\sig_\times(J)}{\sum_i\sig_\times(e_i)}\ \ge\ 1+\frac{(n-1)(\rho^2\kappa-\varepsilon\bar\omega)}{M},
\]
which grows linearly in $n$ when $\varepsilon<\rho^2\kappa/\bar\omega$ (note $\kappa\le\bar\omega$); when $\rho^2\kappa<\varepsilon\bar\omega$ the lower bound guarantees no premium. Under the weight budget of \Cref{prop:hubbudget}, $\sig_\times(J)\le\sum_i\sig_\times(e_i)+\rho^2\beta s\,n+\rho\varepsilon\,\omega_{\rm tot}$, where $\omega_{\rm tot}$ is the total weight on pairs between distinct branches, and the ratio bound for $\sig_\times(e_i)\ge c$ holds with the same additive correction. For $\varepsilon=0$ these are \Cref{cor:hub,prop:hubbudget}.
\end{remark}
\begin{proof}
Adding edges never lowers accessibility, so each pair in $B_i\times H$ gains under $J$ at least what it gains under $e_i$ alone, and every other pair has nonnegative gain. For a pair $(u,v)\in B_i\times B_j$, the old accessibility is at most $\varepsilon$ and the route through $e_i$ and $e_j$ has accessibility $\rho^{2+\dist_G(u,b_i)+\dist_G(b_j,v)}$, so its gain is at least that minus $\varepsilon$; summing with weights gives the lower bound. For the ratio, the sum over ordered pairs is at least $n(n-1)(\rho^2\kappa-\varepsilon\bar\omega)$, which is nonnegative under the stated condition, and the denominator is at most $nM$. For the upper bound, every route other than the natural one and the old ones contains a segment of $G$ between two remote branches and a new edge, so has accessibility at most $\rho\varepsilon$ (the argument of \Cref{prop:interremote}); hence each pair gains at most its natural route plus $\rho\varepsilon$, and the natural routes of the pairs $B_i\times B_j$ sum to at most $\rho^2\beta s\,n$ as in the proof of \Cref{prop:hubbudget}.
\end{proof}

\emph{Scholium.} Links combine. Two crosscuts
into the same intermediary field are worth more together than apart,
by an amount that is largest when they land at the same place. A field that many others connect to becomes a hub: under the corollary's uniform coupling and bounded-link assumptions, $n$ links produce a quadratic interaction premium. These assumptions carry a cost in the regression constructions. If the weights obey the total-variance or information budget of \Cref{prop:Wprops,prop:Wvec,prop:Wcat}, a uniform coupling independent of $n$ is impossible and the premium is at most a constant factor (\Cref{prop:hubbudget}). A quadratic premium therefore requires pairwise weights that overlap, with many sources carrying largely the same information about the same targets, as can occur when mathematics, statistics, and computation are useful across many fields. In that case the quadratic count is a property of the pairwise-weight functional and may overcount what a joint analysis would credit. For fixed $0<\rho<1$, a chain has only
linearly many pairs of fields at each bounded path distance; with
bounded component sizes and pair weights, geometric decay makes its
total pairwise contribution at most linear in the chain length. The
comparison is between these stated architectures and assumptions, not
a universal law for arbitrary weighted graphs.

\paragraph{Path completion on a tree of fields.} For mutually disconnected fields, each connected, joined along a tree by fixed candidate links, the value of any set of links decomposes exactly into a sum over pairs of fields, each present only when every link on the path between them is selected. The set function is therefore monotone and supermodular, and complementarity among links can be of any order (\Cref{thm:tree}, stated and proved in \Cref{app:treeproof}). The representation is stated and proved for $\varepsilon=0$ only. The chain and the star are its two basic cases, and for these remote versions are given (\Cref{prop:inter,prop:interremote,cor:hub,rem:hubremote}). With alternative routes a link can substitute for another, which is the substitution half of \Cref{prop:modular}.

\begin{proposition}[Substitutes and complements]\label{prop:modular}
As a function of the set of added edges, significance is in general
neither submodular nor supermodular.
\begin{enumerate}[label=(\alph*),leftmargin=2em]
\item \emph{Substitution.} Parallel links between the same two fields
substitute across the divide,
\[
\sig_\times(\{e,e'\})-\sig_\times(\{e\})\le\sig_\times(\{e'\})
\]
(\Cref{prop:first}), up to the additive correction $\rho\varepsilon\|\Omega_{BA}\|_1$ of that proposition, which vanishes for disconnected fields; and the marginal value of $e'$ can fall strictly
when $e$ is added (\Cref{rem:redund}). So $\sig$ is not supermodular.
\item \emph{Complementarity.} Links in series through an intermediary
field are complements: in the setting of \Cref{prop:inter},
$\sig(e_B\mid G+e_A)=\sig(e_B\mid G)+I$ with $I\ge0$, and $I>0$
exactly when $W(v,u)+W(u,v)>0$ for at least one pair
$u\in A$, $v\in B$. For remote fields $I$ is replaced by an interaction $I_\varepsilon$ with $|I_\varepsilon-I|\le3\varepsilon\|\Omega_{BA}\|_1$ (\Cref{prop:interremote}), and complementarity holds once $I$ exceeds that amount. So $\sig$ is not submodular.
\end{enumerate}
Consequently no general diminishing-returns assumption and no general
increasing-returns assumption holds for crosscuts, and greedy
selection of links is not guaranteed to be optimal
(\Cref{ex:select}).
\end{proposition}
Part (a) is the strict marginal decrease exhibited in
\Cref{rem:redund}, together with the general cross-part inequality in
\Cref{prop:first}. Part (b) is the positive interaction term in
\Cref{prop:inter}; it is strict exactly when at least one positively
weighted pair connects the two outer fields. Thus neither diminishing returns nor increasing returns holds in general. That the reduction in average shortest-path length under edge addition is neither submodular nor supermodular was shown for connected unweighted graphs in \cite{parotsidis}. The statement here concerns pairwise-weighted, exponentially discounted accessibility, includes disconnected components, and identifies the two mechanisms: substitution across a divide and series complementarity through an intermediary.

\begin{figure}[!htbp]
    \centering
    \includegraphics[width=1\linewidth,height=0.38\textheight,keepaspectratio]{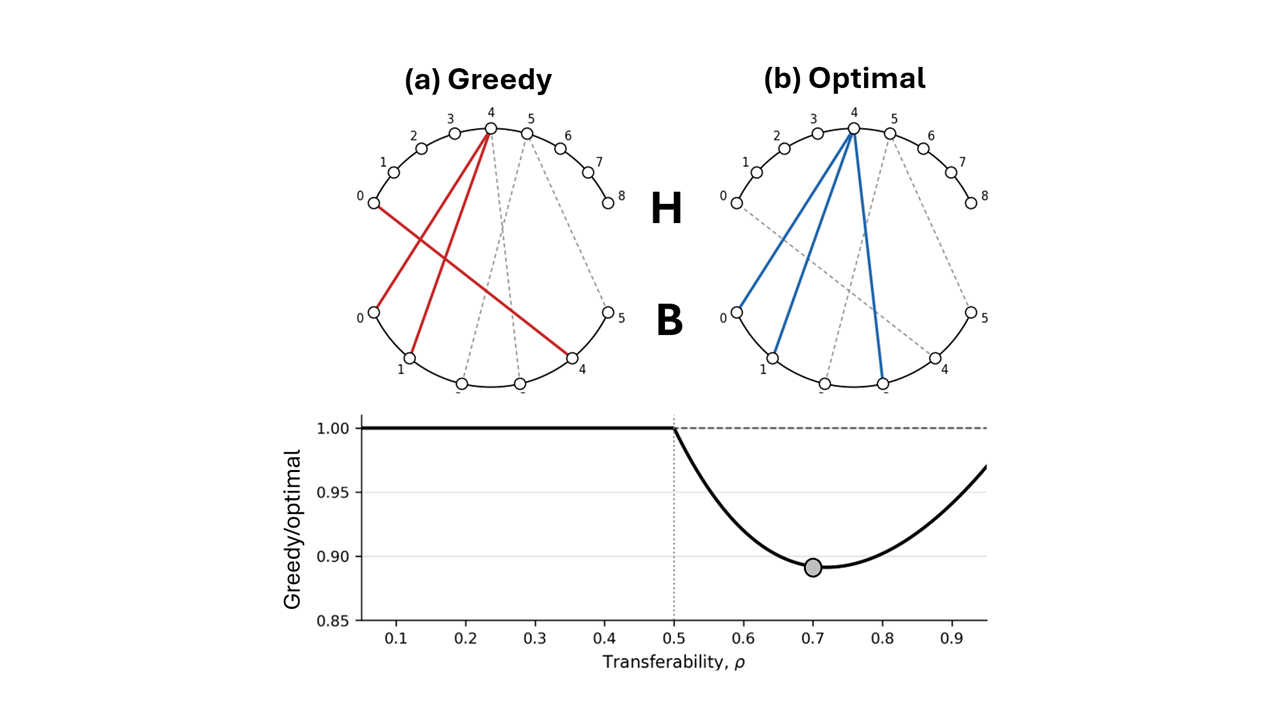}
    \caption{Example~\ref{ex:select}: greedy versus optimal selection of three links.
    Panels (a) and (b) show the selected links at $\rho=0.7$: the greedy set
    $\{0,1,4\}$ (red) and the optimal set $\{0,1,3\}$ (blue), respectively.
    Dashed lines indicate unselected candidate links. Panel (c) shows the ratio
    of the greedy significance to the optimal significance as a function of
    transferability $\rho$.}
    \label{fig:select}
\end{figure}

\begin{example}[Selecting links versus ranking them, see \Cref{fig:select}]\label{ex:select}
Let the hub be a path \(H_0,\dots,H_8\), and let
\(B_0,\dots,B_5\) be six isolated nodes. Define the pairwise weights by
\[
W(v,u)=
\begin{cases}
1,&v\ne u,\ v,u\in\{H_0,B_0,\dots,B_5\},\\
0,&\text{otherwise}.
\end{cases}
\]
The six candidate links join \(B_i\) to \(H_{q_i}\), where
\[
(q_0,\dots,q_5)=(4,4,5,4,0,5).
\]
Choose three links to maximize the increase in \(F\). Greedy selection, which adds at each step the link with the largest marginal significance, returns the set \(\{0,1,4\}\). This is optimal for \(\rho\leq 0.5\). For larger \(\rho\), the optimal set is \(\{0,1,3\}\), with all three links joining the branches to \(H_4\). Greedy selection reaches about \(92\%\) of the optimal increase at \(\rho=0.6\) and \(89\%\) at \(\rho=0.7\) (\Cref{fig:select}; values in \Cref{app:selectdata}).
\end{example}

\emph{Scholium.} In this example, at low transferability the
interactions among links are small and candidate connections can be
ranked one by one. At higher transferability links reinforce through the
hub, and the best portfolio is chosen as a set: it can drop a link that
lands far from the others in favour of links that land together. At
$\rho=0.7$, for example, the greedy first choice is link $4$, landing
at $H_0$, with singleton significance $1.40$; each of the links in
the optimal set $\{0,1,3\}$, landing at $H_4$, has singleton
significance $0.34$. Adding links $0$, $1$, and $3$ in that displayed
order gives successive marginal gains of $0.34$, $1.32$, and
$2.30$. The increasing marginal gains are the interaction
identified in \Cref{prop:inter}: greedy takes the larger immediate
return at $H_0$ and misses the stronger joint return at $H_4$.

\subsection{Ripeness: timing set by the fields}

Say $G'$ is a \emph{growth} of $G=G_1\sqcup G_2$ (disconnected branches, the case $\varepsilon=0$) if it adds vertices
and edges inside the two branches, with the pairwise weights $W(v,u)$
fixed on the common underlying vertex universe. The weights involving
new vertices are nonnegative.

\begin{proposition}[Monotone ripeness, disconnected branches]\label{prop:ripe}
Under growth, $\sig_{G'}(e)\ge\sig_G(e)$ for every link $e$ joining $G_1$ and $G_2$ with both endpoints old. Consequently, $F^*=\max_e\sig(e)$, the value of the best available crosscut between the two branches, is nondecreasing under growth of either branch.
\end{proposition}
This proof is for $\varepsilon=0$ (for remote branches see \Cref{prop:ripeeps}); it uses that $G_1$ and $G_2$ are disconnected. Growth adds edges only inside the branches, so every cross-pair has infinite distance in both $G$ and $G'$ and a zero baseline contribution in both. After $e$ is added, distances between old cross-pairs in $G'+e$ are at most those in $G+e$, so their contributions can only rise, and pairs involving new vertices contribute nonnegatively. The set of available crosscuts also grows with the vertex set, and each new crosscut has nonnegative value by \Cref{lem:mono}, so the maximum cannot fall. The restriction to links joining the two branches is essential. For a link inside a branch, growth can create a competing route and make the link redundant. Take the path $a\!-\!x\!-\!y\!-\!b$ in $G_1$, $W(b,a)=1$ and $\rho=\tfrac12$: the link $(a,b)$ has value $\rho-\rho^3=\tfrac38$ in $G$, but only $\rho-\rho^2=\tfrac14$ after growth adds a vertex joined to both $a$ and $b$. The point of the proposition is its timing interpretation.

Two assumptions should be kept in view. The proposition holds for weights fixed on the common vertex universe. If growth of a field enriches the baseline predictors of its targets, a regression weight is relative to that baseline (\Cref{rem:baseline}) and can fall, and monotonicity then need not hold for the estimated functional. Growth is also taken not to add edges between the two branches, so a third field that bridges them ends the first-link setting.

\begin{proposition}[Monotone ripeness, remote branches]\label{prop:ripeeps}
Let $G'$ be a growth of $G$ that keeps every edge of $G$, adds vertices and edges, and fixes the weights on the common universe. Suppose the enlarged branches $A'\supseteq A$, $B'\supseteq B$ are $\varepsilon$-remote in $G'$. Then for every link $e$ joining $A$ and $B$ with both endpoints old,
\begin{enumerate}[label=(\roman*),leftmargin=2em]
\item $\sigt_{G'}(e)\ge\sigt_G(e)$, so $\widetilde F^*=\max_e\sigt(e)$ is nondecreasing under growth; this needs no remoteness;
\item $\sig_{\times,G'}(e)\ge\sig_{\times,G}(e)-\ceps\|\Omega_{BA}\|_1$, where $\Omega_{BA}$ is the relevance across the old nodes.
\end{enumerate}
Consequently, let $\Omega_t$ denote the relevance across the divide among the nodes present at time $t$, and suppose the branches remain $\varepsilon$-remote throughout. If $c$ is the cost of a link and $\widetilde F^*(t_0)\ge c+\varepsilon\|\Omega_{t_0}\|_1$, then an available link has $\sig_\times\ge c$ at every $t\ge t_0$; and if some link has $\sig_\times\ge c$ at time $t$, then $\widetilde F^*(t)\ge c-\rho\varepsilon^2\|\Omega_t\|_1$. The worthwhile moment is thus fixed by the growth of the two fields up to a window of width of order $\varepsilon\|\Omega\|_1$, with $\Omega$ evaluated at the time considered; because the relevance across the divide can grow with the fields, this window can widen over time.
\end{proposition}
\begin{proof}
(i) Profiles are computed from distances, which do not increase when edges are added, and the weights on old nodes are unchanged; terms involving new nodes are nonnegative. (ii) Since all gains are nonnegative, $\sig_{\times,G'}(e)$ is at least the contribution of the old pairs, which by the lower bound in \Cref{prop:bridge}, applied in $G'$ where the old pairs are $\varepsilon$-unreachable, is at least $\sigt_{G'}^{\rm old}(e)-\varepsilon\|\Omega_{BA}\|_1$. By (i) this is at least $\sigt_G(e)-\varepsilon\|\Omega_{BA}\|_1$, and $\sigt_G(e)\ge\sig_{\times,G}(e)-\rho\varepsilon^2\|\Omega_{BA}\|_1$ by \Cref{prop:bridge}(i) in $G$, where the branches are remote because $G\subseteq G'$. For the consequence, the same argument applied to the nodes present at $t_0$ gives $\sig_{\times,t}(e)\ge\sigt_{t_0}(e)-\varepsilon\|\Omega_{t_0}\|_1$ for every $t\ge t_0$ and every link $e$ with endpoints present at $t_0$.
\end{proof}
The exact monotonicity of $\sigt$ in any graph is the source of the monotonicity of $\sig_\times$. What fails in general is monotonicity of $\sig$ itself, because growth can create a competing route; the example above, a link inside a branch made redundant by growth, is exactly the old-route term that is zero for disconnected branches and at most $\varepsilon$ for remote ones. Remoteness must persist under growth: a third field that bridges the branches ends the first-link setting.

\emph{Scholium.} Suppose establishing a given link costs $c$. Then the link becomes worthwhile at the first time
$F^*(t)\ge c$ (for $\varepsilon=0$; for remote branches up to the window of \Cref{prop:ripeeps}), and by monotonicity it stays worthwhile. That earliest
time is fixed by the growth of the two fields, not by any individual.
For a first link between separate fields, it is the earliest time
at which an available link has significance at least $c$. Independent
searchers with shared access to the fields and comparable costs face
the same model-implied opportunity threshold. This is a structural
account of why a connection can become available to several searchers
at once; it is not a probability model of search or a prediction that
they will recognize it simultaneously. It also explains long waits
when the pairwise weights or the internal connectivity of either
field are still insufficient.


\subsection{Choosing links and interventions}\label{sec:choosing}

The score $\sig(e\mid G)$ is defined for every candidate crosscut, so
the model ranks candidates and permits comparison of interventions
that change the graph $G$ while leaving the pairwise weights $W$
fixed. Examples include an experiment that adds vertices or edges
within a field, or a bridge between fields. When new vertices are
added, their pairwise weights are already specified on the common
underlying vertex universe. For a fixed candidate set, intervention
raises three distinct questions: which candidate has the largest current significance;
which candidate gains most from a given intervention; and which
candidate can be made more valuable relative to its competitors?
The third question motivates the target's
\emph{leverage}. For a target link $e^*$ and an intervention $J$,
define
\begin{equation}\label{eq:leverage}
\Lambda_J(e^*)=\sig(e^*\mid G+J)-\max_{e\ne e^*}\sig(e\mid G+J).
\end{equation}
This is the margin by which the target stands above its best
competitor after the intervention; the intervention succeeds when
$\Lambda_J(e^*)>0$.

\begin{remark}[Change in leverage]\label{rem:leverage}
For a fixed candidate set, write $\Lambda_\varnothing(e^*)$ for the
baseline leverage and let
$\Delta_J\sig(e)=\sig(e\mid G+J)-\sig(e\mid G)$. Directly from the
definition,
\[
\Lambda_J(e^*)-\Lambda_\varnothing(e^*)
=\Delta_J\sig(e^*)-\left[
\max_{e\ne e^*}\sig(e\mid G+J)-
\max_{e\ne e^*}\sig(e\mid G)\right].
\]
Thus leverage rises precisely when the target's gain exceeds the increase in the best competing score. Because the best competitor can change after the intervention, that increase is not in general the largest individual score change, so the target can gain while its leverage falls. Complementarity can raise a competitor in this way (\Cref{prop:inter}), and an intervention that substitutes for the target link can lower the target's own gain (\Cref{rem:redund}).
\end{remark}

A cost for each intervention completes the choice problem. Joint
placement need not decompose into independent choices of the two
attachment points; \Cref{app:coupling} gives an exact example.

Selecting edges to reduce distances is a well-studied optimization problem, which places these results in context. Shortcut addition to minimize average shortest-path distance admits constant-factor approximations \cite{meyerson}. Selecting $k$ candidate edges that most reduce the average shortest-path length is NP-hard, and the reduction is neither submodular nor supermodular \cite{parotsidis}, as \Cref{prop:modular} shows here in a different setting; selection by the all-pairs sum of distances is also treated in \cite{papagelis}. A demand-weighted version, minimizing the demand-weighted average shortest path by adding a matching, is NP-hard even on a cycle \cite{figiel}. When the added edges are incident to a single node, closeness and harmonic centrality are monotone and submodular \cite{crescenzi}, whereas coverage-type centralities are not in undirected graphs \cite{dangelo}. Ranking candidate edges is also the setting of link prediction \cite{lnk}, where scores are similarity measures computed from the existing graph and are validated against links that later appear; here the score is instead the gain in a functional whose weights are specified independently of the graph.

\begin{lemma}[Single-source placement]
\label{lem:placement}
Let $T$ be a connected component of $G$ (the receiving field) and let $s$ be a node outside $T$, so that $s$ is initially disconnected from $T$. Suppose the only nonzero pairwise weights involving $s$
are $W(v,s)=w(v)\ge0$ for $v\in T$, with all other pairwise weights
zero. For a candidate link $e_r=(s,r)$, $r\in T$,
\begin{equation}\label{eq:placement-score}
\sig(e_r)=\rho\,\Gamma_w(r),\qquad
\Gamma_w(r)=\sum_{v\in T}w(v)\rho^{\dist_T(r,v)}.
\end{equation}
Thus the optimal landing point maximizes the weighted closeness
$\Gamma_w$.
\end{lemma}
This follows because every route from $s$ to $v\in T$ must use the new edge, $T$ being a component of $G$ that does not contain $s$; the route then has length $1+\dist_T(r,v)$, and the reverse ordered pairs have zero weight by assumption. If $s$ were already connected to $T$ by another route, the new edge would compete with it and the score would follow the update rule of \Cref{lem:edgeupdate} instead, so the lemma is a first-link placement result. It is the special case of the first-link form \eqref{eq:bridge} in which the relevance matrix reduces to the single column $w$; for general first links the full directional blocks $W_{B,A}$ and $W_{A,B}$ enter through $\Omega_{BA}$ (\Cref{lem:table}). The uniform and nonuniform target-weight examples below
are special cases of this single-source construction. Maximizing a weighted closeness over landing points is a weighted-median-type location problem \cite{hakimi}.

\begin{remark}[Placement for a remote source]\label{rem:placeremote}
Suppose instead that $s$ is $\varepsilon$-remote from every node of $T$, that is, $\rho^{\dist_G(s,v)}\le\varepsilon$ for $v\in T$, with the same weights. Then \Cref{prop:bridge} with $A=\{s\}$, $B=T$ gives $\rho\Gamma_w(r)-\varepsilon\|w\|_1\le\sig_\times(e_r)\le\rho\Gamma_w(r)+\rho\varepsilon^2\|w\|_1$ with profiles taken in $G$. Two landing points whose weighted closenesses differ by more than $\ceps\|w\|_1/\rho$ keep their order. The comb thresholds, regime sequences and returns of \Cref{sec:examples} are statements about $\Gamma_w$ and hold exactly for the new-route value; for $\sig_\times$ the thresholds move by an amount of order $\varepsilon$ and ties and the narrowest regimes are resolved only within that amount.
\end{remark}

\subsection{Screening candidate first links}\label{sec:screening}

The exact first-link form \eqref{eq:bridge} is bilinear in the endpoint profiles. This turns the screening of candidate first links between two components into a linear-algebra problem, and it shows which reductions are sound. Throughout, $A$ and $B$ are $\varepsilon$-remote branches of $G$, with distances in $A$ and $B$ read as distances of $G$ (these are the within-component distances when $A$ and $B$ are components), and $W\ge0$ as before. In this subsection $\sig(e_{ab}\mid G)$ denotes the first-link score $\sigt(e_{ab})$ of \eqref{eq:bridge}; it equals the cross significance for $\varepsilon=0$ and approximates it with the error bounds of \Cref{rem:remotescreen}.

For a component $A$ let $\mathbf K_A$ be the symmetric $|A|\times|A|$ matrix with entries $(\mathbf K_A)_{ua}=\rho^{\dist_A(a,u)}$, so that its columns are the profiles $\mathbf k_a^{(A)}$, and define $\mathbf K_B$ likewise. Let
\[
\Omega_{BA}=W_{B,A}+W_{A,B}^{\mathsf T}\;\ge0 ,
\qquad
(\Omega_{BA})_{v,u}=W(v,u)+W(u,v),\quad v\in B,\ u\in A,
\]
be the relevance across the divide with both directions combined.

\begin{lemma}[Score table]\label{lem:table}
Let $\mathsf S$ be the $|B|\times|A|$ matrix of first-link scores, $\mathsf S_{ba}=\sig(e_{ab}\mid G)$ with $e_{ab}=(a,b)$. Then
\[
\mathsf S=\rho\,\mathbf K_B\,\Omega_{BA}\,\mathbf K_A .
\]
\end{lemma}
\begin{proof}
By \eqref{eq:bridge}, $\sig(e_{ab}\mid G)=\rho[(\mathbf k_b^{(B)})^{\mathsf T}W_{B,A}\mathbf k_a^{(A)}+(\mathbf k_a^{(A)})^{\mathsf T}W_{A,B}\mathbf k_b^{(B)}]$. The second term is a scalar and equals its transpose, $(\mathbf k_b^{(B)})^{\mathsf T}W_{A,B}^{\mathsf T}\mathbf k_a^{(A)}$. Hence $\sig(e_{ab}\mid G)=\rho\,(\mathbf k_b^{(B)})^{\mathsf T}\Omega_{BA}\,\mathbf k_a^{(A)}$, which is the $(b,a)$ entry of $\rho\,\mathbf K_B\Omega_{BA}\mathbf K_A$ because $(\mathbf K_B)_{bv}=\mathbf k_b^{(B)}(v)$ and $(\mathbf K_A)_{ua}=\mathbf k_a^{(A)}(u)$. \qedhere
\end{proof}
All $|A||B|$ candidate scores therefore come from two matrix products over within-component distance profiles and the cross-component relevance, instead of $|A||B|$ separate recomputations of $F$. Only the support and size of $\Omega_{BA}$ enter: pairs with no relevance contribute nothing, so candidates concentrate near heavily weighted pairs.

\paragraph{Reduction should act on the relevance matrix.} Let $\Omega_{BA}=\sum_i\varsigma_i\mathbf x_i\mathbf y_i^{\mathsf T}$ be a singular value decomposition with $\varsigma_1\ge\varsigma_2\ge\cdots$, let $\Omega^{(r)}$ be its truncation to the first $r$ terms, and put $\mathsf S^{(r)}=\rho\,\mathbf K_B\Omega^{(r)}\mathbf K_A$, with $\varsigma_{r+1}=0$ if $r$ is at least the rank. Let $h_A=\max_{a\in A}\|\mathbf k_a^{(A)}\|_2$ and $h_B=\max_{b\in B}\|\mathbf k_b^{(B)}\|_2$.

\begin{proposition}[Low-rank screening]\label{prop:lowrank}
\begin{enumerate}[label=(\alph*),leftmargin=2em]
\item For all $a\in A$, $b\in B$: $|\mathsf S_{ba}-\mathsf S^{(r)}_{ba}|\le\psi_r:=\rho\,\varsigma_{r+1}h_Ah_B$.
\item If $(\hat a,\hat b)$ maximizes $\mathsf S^{(r)}$, then $\mathsf S_{\hat b\hat a}\ge\max\mathsf S-2\psi_r$.
\end{enumerate}
\end{proposition}
\begin{proof}
(a) $\mathsf S-\mathsf S^{(r)}=\rho\,\mathbf K_BE\mathbf K_A$ with $E=\Omega_{BA}-\Omega^{(r)}$ and $\|E\|_2=\varsigma_{r+1}$. Its $(b,a)$ entry is $\rho(\mathbf k_b^{(B)})^{\mathsf T}E\,\mathbf k_a^{(A)}$, which is at most $\rho\|\mathbf k_b^{(B)}\|_2\,\varsigma_{r+1}\|\mathbf k_a^{(A)}\|_2\le\psi_r$ in absolute value. (b) Let $(a^*,b^*)$ maximize $\mathsf S$. By (a), $\mathsf S_{\hat b\hat a}\ge\mathsf S^{(r)}_{\hat b\hat a}-\psi_r\ge\mathsf S^{(r)}_{b^*a^*}-\psi_r\ge\mathsf S_{b^*a^*}-2\psi_r$. \qedhere
\end{proof}

\begin{remark}[What the reduction exploits]\label{rem:whatreduces}
The screen uses structure in the relevance matrix. If the cross-field relevance concentrates on a few groups of target and source nodes, so that the singular values of $\Omega_{BA}$ decay quickly, a small rank $r$ gives an accurate score table (\Cref{prop:lowrank}). If $\Omega_{BA}$ is sparse, candidates far from its support score near zero and need not be examined, up to the horizon error of \Cref{rem:horizon}. The kernel enters only through the profiles $\mathbf k_a^{(A)}$, which are computed within each field.
\end{remark}

\paragraph{Cluster bounds and exact pruning.} Partition $A$ and $B$ into clusters. For a cluster $C\subseteq A$ let $\mathbf k_C(u)=\rho^{\dist_A(C,u)}=\max_{a\in C}\mathbf k_a^{(A)}(u)$ be its set-distance profile, obtained by one multi-source breadth-first search, define $\mathbf k_D$ likewise for $D\subseteq B$, and put
\[
\mathrm{UB}(C,D)=\rho\,\mathbf k_D^{\mathsf T}\,\Omega_{BA}\,\mathbf k_C .
\]

\begin{proposition}[Cluster bounds]\label{prop:clusters}
Let $C\subseteq A$ and $D\subseteq B$.
\begin{enumerate}[label=(\alph*),leftmargin=2em]
\item $\sig(e_{ab}\mid G)\le\mathrm{UB}(C,D)$ for all $a\in C$, $b\in D$.
\item If $C'\subseteq C$ and $D'\subseteq D$, then $\mathrm{UB}(C',D')\le\mathrm{UB}(C,D)$, and $\mathrm{UB}(\{a\},\{b\})=\sig(e_{ab}\mid G)$.
\item For $c\in C$ and $d\in D$ and all $a\in C$, $b\in D$, with $\omega=\dist_A(a,c)+\dist_B(b,d)$,
\[
\rho^{\omega}\,\sig(e_{cd}\mid G)\;\le\;\sig(e_{ab}\mid G)\;\le\;\rho^{-\omega}\,\sig(e_{cd}\mid G).
\]
Consequently, if every cluster of $A$ has radius at most $\bar r_A$ about its center and every cluster of $B$ has radius at most $\bar r_B$, then the best pair of centers has score at least $\rho^{\bar r_A+\bar r_B}$ times the maximum over all candidates.
\item (Pruning.) Process cluster pairs in nonincreasing order of $\mathrm{UB}$, compute the exact scores of all node pairs of each expanded cluster pair, and keep the incumbent $\sig_{\mathrm{best}}$. Stop at the first cluster pair with $\mathrm{UB}\le(1+\xi)\,\sig_{\mathrm{best}}$, for a tolerance $\xi\ge0$. Then $\max\sig\le(1+\xi)\,\sig_{\mathrm{best}}$; for $\xi=0$ the incumbent is the exact maximum. The same holds if clusters are refined adaptively during the search.
\end{enumerate}
\end{proposition}
\begin{proof}
(a) $\Omega_{BA}\ge0$ entrywise and $\mathbf k_a^{(A)}\le\mathbf k_C$, $\mathbf k_b^{(B)}\le\mathbf k_D$ entrywise, so $(\mathbf k_b^{(B)})^{\mathsf T}\Omega_{BA}\mathbf k_a^{(A)}\le\mathbf k_D^{\mathsf T}\Omega_{BA}\mathbf k_C$; apply \Cref{lem:table}. (b) A subset has a smaller maximum, so $\mathbf k_{C'}\le\mathbf k_C$ and $\mathbf k_{D'}\le\mathbf k_D$; and $\mathbf k_{\{a\}}=\mathbf k_a^{(A)}$, so $\mathrm{UB}(\{a\},\{b\})$ is the score by \Cref{lem:table}. (c) By the triangle inequality in $A$, $\dist_A(c,u)\le\dist_A(c,a)+\dist_A(a,u)$ and $\dist_A(a,u)\le\dist_A(a,c)+\dist_A(c,u)$, so $\rho^{\dist_A(a,c)}\mathbf k_c^{(A)}\le\mathbf k_a^{(A)}\le\rho^{-\dist_A(a,c)}\mathbf k_c^{(A)}$ entrywise, and likewise in $B$. Since $\Omega_{BA}\ge0$, the bilinear form is monotone in each nonnegative argument, which gives the two-sided bound by \Cref{lem:table}. For the consequence, let $(a^*,b^*)$ be optimal with $a^*\in C$, $b^*\in D$; then $\max\sig\le\rho^{-(\bar r_A+\bar r_B)}\sig(e_{cd}\mid G)$ for the centers $c,d$ of those clusters. (d) Every unexpanded cluster pair has $\mathrm{UB}$ at most the stopping value, hence at most $(1+\xi)\sig_{\mathrm{best}}$, and by (a) every candidate inside it has score at most that. Expanded pairs were scored exactly, so $\sig_{\mathrm{best}}$ dominates them. By (b), refinement never loosens a bound. \qedhere
\end{proof}

\begin{remark}[Screening for remote branches]\label{rem:remotescreen}
\Cref{lem:table,prop:lowrank,prop:clusters} and \Cref{rem:horizon} hold for $\sigt$ without change, since they use only nonnegativity of $\Omega_{BA}$ and the triangle inequality for $\dist_G$. For the cross significance, \Cref{prop:bridge} gives $\sigt-\varepsilon\|\Omega_{BA}\|_1\le\sig_\times\le\sigt+\rho\varepsilon^2\|\Omega_{BA}\|_1$. Two consequences follow. First, if $\hat e$ maximizes the rank-$r$ table $\mathsf S^{(r)}$, then $\sig_\times(\hat e)\ge\max\sig_\times-(2\psi_r+\ceps\|\Omega_{BA}\|_1)$. Second, pruning is exact for $\sig_\times$ if $\mathrm{UB}$ is replaced by $\mathrm{UB}+\rho\varepsilon^2\|\Omega_{BA}\|_1$, or if the node pairs of an expanded cluster pair are scored by \eqref{eq:edgeupdate-score} with the sum restricted to the cross pairs $(B\times A)\cup(A\times B)$; the unrestricted sum is the total significance, which includes the collateral part $\sig_\circ$.
\end{remark}

\begin{remark}[Candidates inside a component]\label{rem:majorant}
For any graph $G$ and any non-edge $e=(a,b)$, with profiles taken over all of $V$ and $\overline\sig(a,b)=\rho\,\mathbf k_b^{\mathsf T}(W+W^{\mathsf T})\mathbf k_a$, we have $\sig(e\mid G)\le\overline\sig(a,b)$, with equality when $a$ and $b$ lie in distinct components. Indeed, in \eqref{eq:edgeupdate-score} each bracket is at most the larger of the two new-route terms, hence at most their sum, and the sum over $(u,v)$ of the new-route terms is $\overline\sig(a,b)$. All statements above hold for $\overline\sig$ with $\Omega_{BA}$ replaced by $W+W^{\mathsf T}$ on all of $V$. The pruning in \Cref{prop:clusters}(d) remains valid when the node pairs of an expanded cluster pair are scored exactly by \eqref{eq:edgeupdate-score}, since $\sig\le\overline\sig\le\mathrm{UB}$. The ratio guarantee in (c) then concerns $\overline\sig$, not $\sig$, and the bound can be loose when the new route competes with a short existing one.
\end{remark}

\begin{remark}[Horizon truncation]\label{rem:horizon}
For a horizon $\bar d\ge0$ let $\sig_{\bar d}$ be the first-link score computed with profiles whose entries beyond graph distance $\bar d$ are set to zero. Then $\sig_{\bar d}\le\sig$ and
\[
\sig-\sig_{\bar d}\le\rho^{\bar d+2}\bigl(\mathbf 1^{\mathsf T}\Omega_{BA}\mathbf k_a^{(A)}+(\mathbf k_b^{(B)})^{\mathsf T}\Omega_{BA}\mathbf 1\bigr).
\]
Indeed, truncated entries are at most $\rho^{\bar d+1}$, and untruncated entries are at most $1$. The profile matrices can thus be sparse, with a controlled error, whenever $\rho^{\bar d}$ is small.
\end{remark}

\begin{remark}[Scope]\label{rem:screenscope}
These are exactness and bounding statements, not complexity guarantees. How much a cluster-level search prunes depends on $\rho$ and on the cluster radii: the factor $\rho^{\bar r_A+\bar r_B}$ in \Cref{prop:clusters}(c) is conservative and informative only when clusters are small relative to $1/\log(1/\rho)$, and in graphs of small diameter balls of moderate radius are large and the bounds loosen. No evaluation on real graphs is attempted here. Because the weights $W$ are themselves estimated (\Cref{app:regressionW}), exact optimization of the score is only as meaningful as the weights; \Cref{prop:lowrank} and \Cref{prop:clusters} quantify the loss from screening, not from estimation. Two further limits apply. The bound $\psi_r$ is absolute and involves $h_Ah_B\le\sqrt{|A||B|}$, so it is informative mainly when $\varsigma_{r+1}$ is small on that scale. Forming $\mathbf K_A$ and $\mathbf K_B$ requires distances within each field, at a cost that grows quadratically with field size unless the horizon truncation of \Cref{rem:horizon} is used.
\end{remark}

\emph{Scholium.} The best first link is found by a weighted nearest-pair search: by \Cref{lem:table} the score rewards endpoints that are jointly close, within their own fields, to the endpoints of heavily weighted pairs across the divide. At low transferability the table reduces to the relevance matrix, $\mathsf S\approx\rho\,\Omega_{BA}$ (the small-$\rho$ limit of \Cref{lem:limits}); as transferability grows, the geometry of each field increasingly decides. Where search is costly, one should reduce the relevance matrix (\Cref{prop:lowrank}), and, because relevance is nonnegative, whole clusters of candidates can be discarded without error (\Cref{prop:clusters}); the gain depends on $\rho$ and on diameter (\Cref{rem:screenscope}).

\section{Lessons from structured examples}\label{sec:examples}

The results above hold exactly for disconnected branches and with the stated corrections for remote ones, except where an architecture is stated (the hub corollary and the tree-of-fields theorem). To see how the best
landing point behaves, one studies families where the maximizer can be
computed exactly: trees, double-stars, and combs (a path with pendant
leaves). These are used as a controlled setting in which the dependence
of an answer on its inputs can be exhibited exactly; their exact counts are collected in the appendices. The purpose is to show how the best landing point depends on transferability and on the target weights. By \Cref{lem:placement} the best landing point is the maximizer of
target-weighted closeness $\Gamma_w$, so these families study exactly
that maximizer as $\rho$ and $w$ vary. For a remote rather than disconnected source the cross significance differs from $\rho\Gamma_w$ by at most the threshold times the total target weight (\Cref{rem:placeremote}), so the regime results are exact statements about $\Gamma_w$ and carry over to the cross significance wherever the margins exceed that amount. Three general lessons emerge.

\subsection{Two pictures of the best landing point}

For a node $r$, $C_r(\rho)=\sum_kn_k(r)\rho^k$ with $n_k(r)$ the number
of nodes at distance $k$.

\begin{lemma}[Limits]\label{lem:limits}
As $\rho\to0$ and, writing $\rho=e^{-\theta}$, as $\theta\to0$ (that is, $\rho\to1$),
\begin{equation}\label{eq:centrality-limits}
\begin{aligned}
C_r(\rho)&=1+\deg(r)\rho+O(\rho^2),\\
C_r&=|V|-\theta\sum_v\dist(r,v)+O(\theta^2),\\
\Gamma_w(r)&=w(r)+\rho\sum_{v\sim r}w(v)+O(\rho^2),\\
\Gamma_w(r)&=\sum_vw(v)-\theta\sum_vw(v)\dist(r,v)+O(\theta^2).
\end{aligned}
\end{equation}
\end{lemma}
The first expansion keeps the degree term, so local degree determines
the leading comparison. In the second, $e^{-\theta d}=1-\theta d+
O(\theta^2)$, so the first nonconstant term is minus the
(distance-weighted) sum of distances. The same expansions with target
weights give the two stated analogues.

In the single-source placement problem, the low-$\rho$ limit favors
landing points with large target weight at the node itself, with
neighbouring target weights entering at the next order. As $\rho$
increases, target weights farther away matter more. In the high-$\rho$
limit, the preferred point minimizes the target-weighted sum of
distances. Thus the preferred landing point reflects the balance
between the target-weight profile and graph geometry.

\subsection{The switch depends on local richness}

For an edge $rs$ of a tree, deleting it separates the tree into sides
$T_r,T_s$ containing $r,s$. Put
$N_r=\sum_{v\in T_r}\rho^{\dist(r,v)}$ and
$N_s=\sum_{v\in T_s}\rho^{\dist(s,v)}$. The centrality identity is
\begin{equation}\label{eq:tree-edge-identity}
C_s-C_r=(1-\rho)(N_s-N_r).
\end{equation}
which follows because $C_r=N_r+\rho N_s$ and $C_s=N_s+\rho N_r$.
It is the local comparison used in the next result.

\begin{proposition}[Richness threshold]\label{prop:threshold}
Let a path $v_0,\dots,v_L$ ($L\ge2$) carry $m\ge2$ pendant leaves at each
of $v_0$ and $v_L$. Then
\[
C_t-C_{t+1}=(\rho^{L-t}-\rho^{t+1})\,[1-m(1-\rho)].
\]
With $\rho^*=1-1/m$: for $\rho<\rho^*$ the two endpoint centers are
best; at $\rho^*$ all spine vertices tie; for $\rho>\rho^*$ the middle
of the spine is best. The threshold depends on the richness $m$ and
not on the length $L$.
\end{proposition}
For adjacent spine vertices, remove their common edge and let $N_r$
and $N_s$ be the discounted sizes of the two resulting sides measured
from their respective endpoints. Their centralities satisfy
$C_t-C_{t+1}=(1-\rho)(N_r-N_s)$. Substituting the path and leaf counts
produces the displayed factorization. For $t<(L-1)/2$, the distance
factor has a fixed sign, so the switch occurs exactly when
$1-m(1-\rho)$ changes sign, at $\rho^*=1-1/m$. Symmetry gives the
corresponding comparison on the other half of the path.

What decides when the preferred landing point switches from a rich
local hub to a central position is how rich the local neighbourhoods
are, not how far apart things are.

\subsection{The verdict depends on target weights and transferability}

Call a \emph{regime} a maximal interval of $\rho\in(0,1)$ on which one
candidate landing point is the maximizer of the score at all but finitely many points. Candidates with identical score functions count as one, and an isolated tie does not end a regime.

\begin{theorem}[Uniform target weights, four-vertex comb]\label{thm:four}
For a comb with spine $0\!-\!1\!-\!2\!-\!3$ and $l_i\ge0$ pendant leaves
at vertex $i$, under uniform target weights at most three of the four spine
vertices are ever strict maximizers, no maximizer leaves and later
returns, and the maximizer has at most three regimes as $\rho$
varies. The bound is attained.
\end{theorem}
The proof is given in \Cref{app:four}.

\begin{proposition}[Nonuniform target weights, same architecture]\label{prop:nonuni}
On the comb with leaf counts $(2,3,1,5)$ there are nonnegative
target-weight profiles $w$ for which the maximizer sequence over all fifteen
vertices is $0\to2\to3\to2$ (four regimes) and
$0\to2\to3\to2\to1\to2$ (six regimes). The maximizer returns to an
earlier landing point after another has been better.
\end{proposition}

\begin{figure}
    \centering
    \includegraphics[width=\linewidth,trim=170pt 155pt 170pt 155pt,clip]{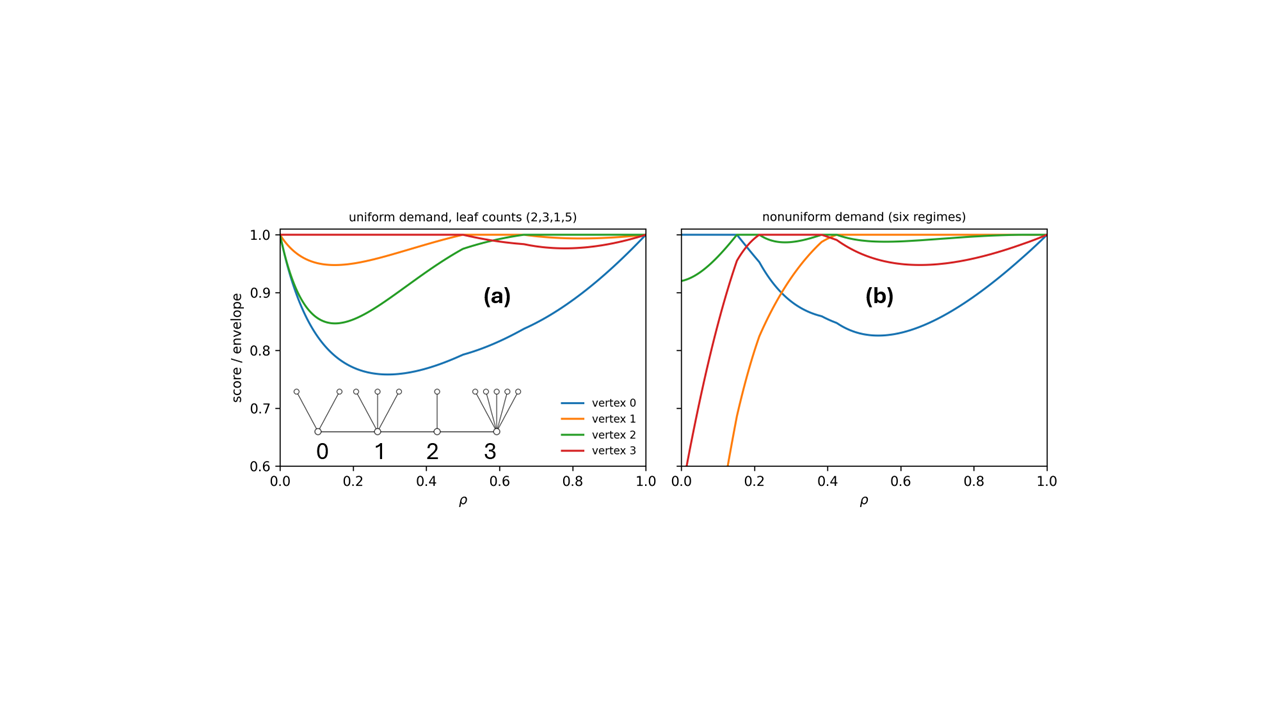}
    \caption{Landing-point envelopes on the comb as a function of transferability $\rho$. The inset beneath the left panel shows the comb topology with four backbone vertices and leaf counts $(2,3,1,5)$. (a) Uniform target weights. (b) Nonuniform target weights from \Cref{app:weighted}, exhibiting the six-regime sequence $0\to2\to3\to2\to1\to2$.}
    \label{fig:envelopes}
\end{figure}

Explicit distributions are in \Cref{app:weighted}. Returns are possible, not typical: they persist under small perturbations of the weights, but the narrowest regimes disappear under changes of a few percent. The corresponding score envelopes are shown in \Cref{fig:envelopes}. The optimal landing point depends not only on network geometry and transferability but also on the distribution of target demand. Under nonuniform demand, it changes nonmonotonically with \(\rho\), following the sequence \(0\to2\to3\to2\to1\to2\). Larger structures
show the same behaviour even under uniform target weights. 

\begin{lemma}[Parent versus leaf]\label{lem:leaf}
For a vertex $s$ of degree one in a connected receiving field $T$, attached to $p$,
$\Gamma_p-\Gamma_s=(1-\rho)\big[\sum_{v\ne s}w(v)\rho^{\dist(p,v)}-w(s)\big]$.
Under uniform target weights, if $T$ has at least three vertices, the parent always strictly dominates $s$.
When all target weight is concentrated at $s$ the leaf is strictly better for
every $\rho$.
\end{lemma}
The formula follows by splitting the target-weight sum into the leaf
itself and all other vertices. For every $v\ne s$,
$\dist(s,v)=\dist(p,v)+1$, while the leaf's own contribution is
$w(s)$. Under uniform target weights the bracket is positive when $T$ has at
least three vertices, because then $p$ has a neighbor other than $s$ and the sum is at least $1+\rho$; when all target weight is at the leaf, the parent has
score $\rho$ and the leaf has score $1$. The argument uses only that $s$ has degree one and that $T$ is connected, so $T$ need not be a tree.

\emph{Scholium.} Under uniform target weights the best
place to attach a connection is never a pendant node of the receiving
field, because its parent always does better; when target weight is
concentrated at a leaf, that leaf is the best landing point. A
connection's rank among candidate landing points is a function of the
target-weight profile $w$ and the transferability $\rho$. On a simple
architecture with uniform weights the verdict is simple; with
nonuniform weights it can change several times as $\rho$ varies and
can return to an earlier answer; on larger architectures it can do so
even under uniform weights.

\section{Discussion}

The framework is meant to help search for crosscuts. Given a phenomenon of interest, pairwise relevance scores indicate which other parts of a knowledge graph may be worth investigating for transfer, and the structure of the graph determines how much a candidate connection would improve accessibility. The result is a way of prioritizing connections for further examination; it does not validate them. The framework scores the structural opportunity for discovery that a proposed connection creates. 

The results can be read as answers to seven questions about a proposed crosscut. 
\begin{itemize}[leftmargin=1.5em,itemsep=2pt,topsep=3pt]
\item \emph{What counts as a discovery or an insight?} A discovery is a new connection that lifts a relevant pair of nodes from remote, with accessibility below a threshold $\varepsilon$, to accessible; for $\varepsilon=0$ the pair was literally unreachable. An insight is the special case in which the new connection is a single link between two remote bodies of knowledge. Whether something counts depends on the threshold, while the value of the connection changes smoothly. Shortcuts between pairs that are already accessible improve access but are not discoveries in this sense (\Cref{def:remote,def:disc,def:insight,rem:detour}).
\item \emph{What is a first link worth?} Its value is a sum over pairs of nodes across the divide: how relevant each source is to each target, weighted by how close the link's endpoints are to the nodes involved. It is computed separately for each direction, so one link can be a large discovery from field $A$ to field $B$ and nothing in the reverse direction (\Cref{prop:bridge,eq:directional}).
\item \emph{What do further links add?} No new first-order reach. Once two fields are linked, a second link adds across the divide at most what the best single link would have added alone, and it can reorganize the fields from within (\Cref{prop:first,rem:redund}).
\item \emph{Do links combine?} Sometimes they reinforce each other and sometimes they overlap. Links in series through an intermediate field are complements, and parallel links between the same two fields are substitutes. Because both occur, there is no general rule of diminishing or of increasing returns, and choosing links one at a time can miss the best set. A field that many others connect to gains a large bonus only when what it offers them overlaps; under a total budget on relevance, with fields of bounded size and links that are each worth something on their own, the bonus is at most a constant factor. For remote fields the bonus requires in addition that the relevance landing near the link endpoints be large compared with the threshold. For disconnected fields arranged in a tree, the total gain splits into terms that appear only once the whole path between two fields is in place; this decomposition is established only for disconnected fields (\Cref{prop:inter,prop:interremote,prop:modular,ex:select,cor:hub,rem:hubremote,prop:hubbudget,thm:tree}).
\item \emph{When is a connection worth making?} The value of the best available connection between two fields cannot fall as nodes and edges are added to the fields. A connection therefore becomes worthwhile when that value first exceeds its cost, a moment set by the state of the two fields rather than by the searcher (\Cref{prop:ripe,prop:ripeeps}).
\item \emph{Where should it land, and how firmly?} For a single source, the best landing point in the receiving field is the one that is closest, on a relevance-weighted basis, to the nodes the source bears on. Which node that is depends on how fast accessibility fades with distance and on where the relevance lies, and the answer can switch more than once and even return to an earlier choice. A ranking is thus conditional on those two inputs and is not a property of the graph alone (\Cref{lem:placement,rem:placeremote,prop:threshold,thm:four,prop:nonuni}).
\item \emph{Which candidates should be examined?} For two remote fields the scores of all candidate first links come from one matrix expression in the relevance across the divide and the within-field distance profiles. They can be screened by reducing the relevance matrix to its dominant patterns, with an absolute error bound that is informative when its singular values decay quickly, or by bounding whole clusters of candidates so that those that cannot beat the incumbent are discarded without error. What is established is exactness and bounds. How much is pruned depends on $\rho$ and on the cluster radii, and the bounds loosen in graphs of small diameter. Within a connected field the same quantities are upper bounds only. Building the distance profiles costs time quadratic in the field size unless horizon truncation is used, and the screening is only as meaningful as the weights it is applied to, so it should be read together with their estimation. (\Cref{lem:table,prop:lowrank,prop:clusters,rem:remotescreen,rem:majorant,rem:horizon,rem:screenscope}).
\end{itemize}

Two things hold across these answers. The value of a crosscut depends on the relevance weights, on how fast accessibility fades with distance, and on where the relevance lies, so a ranking is best reported together with the inputs over which it holds. The model separates creating reach from improving access: discovery and insight concern the first, later links the second. Of the results, the separation of first links from further links, the first-link value, the way links combine, the timing result, and the dependence of rankings on the inputs form the core. The rest show how the core behaves in particular architectures or how to compute with it.

Selecting links to reduce distances is a known optimization problem, and the failure of diminishing and increasing returns under edge addition is known for it \cite{parotsidis}; the setting here differs in that the weights are directional and the branches are remote. Swanson's ABC model infers a link between literatures $A$ and $C$ from links of each to an intermediate literature $B$ \cite{swanson,swansmal}; in the present framework this is a chain of fields in series through an intermediary (\Cref{prop:inter,prop:interremote}), with conditional co-occurrence (\Cref{sec:proxy}) as one way to supply the weights. Structural-hole and weak-tie measures \cite{granovetter,burt} value a link by the position of its endpoints, without relevance weights, and path-summing measures \cite{katz} accumulate all routes where this model uses the best one (\Cref{sec:model}).

The framework is complementary to work that documents which combinations prove valuable after the fact \cite{uzzi} and to literature-based discovery, which surfaces candidate connections from text \cite{swanson}. In short, link prediction asks which missing relations probably exist, shortcut optimization asks how to improve accessibility, and this model asks which newly represented relations are worth making because of the explanatory relevance they make accessible.

\section{Conclusion}

We have developed a graph-based framework for guiding the search for connections between distant branches of knowledge. A candidate connection is scored by the relevant knowledge it makes accessible, using directional relevance scores and the geometry of the graph. A discovery lifts a relevant pair from remote to accessible (from unreachable to reachable when the branches are disconnected); an insight is such a discovery made by the first link between two remote bodies of knowledge. Links can reinforce or duplicate one another, the value of the best available connection grows as nodes and edges are added to the fields, and the best place to connect depends on how far relevance carries and where it lies. Because the first-link value is bilinear, all candidate first links between two fields are scored by one matrix expression and can be screened with a controlled error or pruned exactly. The first-link form is exact for disconnected branches and holds with a correction of the order of the threshold times the relevance across the divide for remote ones; the path-completion decomposition on a tree of fields is established only for disconnected fields. Applying the screening to large knowledge graphs and comparing the weight estimators on crosscut-ranking tasks is the natural next step. 

\section*{Acknowledgment}

The author thanks Cogan Shimizu for introduction to knowledge graphs and Ian Foster for stimulating discussions. This preprint is based upon work supported by Laboratory Directed Research and
Development (LDRD) funding from Argonne National Laboratory, provided by the
Director, Office of Science, of the U.S.~Department of Energy under Contract
No.~DE-AC02-06CH11357. The U.S.~Government retains for itself, and others
acting on its behalf, a paid-up nonexclusive, irrevocable worldwide license in
said article to reproduce, prepare derivative works, distribute copies to the
public, and perform publicly and display publicly, by or on behalf of the
Government.

\appendix

\section{Operational pairwise weights}\label{app:regressionW}

The graph results of this paper use the data of a knowledge graph
through a single object: a nonnegative weight $W(v,u)$ for each ordered
pair of nodes, discounted by a function of graph distance. This section
states what is required of $W$, gives a definition from nested
predictive models, shows why the obvious estimate fails, and gives
estimators that do not let sampling noise accumulate.

\paragraph{Status of the constructions.} This appendix separates five contributions. (i) The weights are defined at the population level (\Cref{def:W} and its vector and categorical counterparts). (ii) Naive in-sample estimates have a known positive noise floor (\Cref{prop:floor}). (iii) The estimators (E1)--(E5) are proposed corrections for that bias and for uncertainty, and their stated properties are proved under the stated models, to first order or asymptotically where indicated. (iv) The graph results of the main text require only fixed nonnegative weights; signed estimates are tools for estimating those weights and do not inherit the structural theorems. (v) No comparative evaluation of the estimators, and no evaluation of the resulting rankings on real graphs, is attempted.

\subsection{What the graph results require}

With the exponential kernel $\eta(d)=\rho^d$, the value of a graph $G$ is
\begin{equation}\label{eq:FG}
F_G=\sum_{(v,u)}W(v,u)\,\rho^{\,\dist_G(v,u)},\qquad
\sig(J)=F_{G+J}-F_G ,
\end{equation}
where $W(v,u)=0$ when $v=u$. The results on monotonicity, the pairwise
form, transferability limits, sequencing, interaction through
intermediaries, the tree of fields, ripeness and robust rankings use
$W$ only through two requirements.
\begin{itemize}[leftmargin=2em]
\item[(W1)] $W(v,u)\ge0$ for every ordered pair.
\item[(W2)] $W$ is \emph{fixed}: it does not depend on the graph $G$ or
on the crosscut $J$ being evaluated. For growth comparisons, all
vertices are understood to belong to a common underlying universe on
which $W$ is fixed; newly added vertices already have their weights
specified on that universe.
\end{itemize}
These hold for any definition of $W$ that satisfies them. Under
\eqref{eq:FG}, $W(v,u)$ is an operational score of pairwise predictive
relevance for the potential transfer from $u$ to $v$, defined
independently of whether the two nodes are connected in the graph. The
factor $\rho^{\dist(v,u)}$ represents the accessibility assigned to
that score by the graph. A crosscut changes this modeled accessibility
by changing the distance between the nodes. In particular, $W$ is
defined independently of the graph, so no coupling law fitted on linked
pairs need be extrapolated to unlinked ones. Its regression form does require $Y_v$ and $X_u$ to be observed on a common set of units; where they are not, $W$ must be replaced by a proxy $\widetilde W$, and results are then conditional on it (\Cref{sec:proxy,rem:elicited}).

\subsection{Definition from nested predictive models}

Let node $v$ carry a response $Y_v$ with $\operatorname{Var}(Y_v)>0$
and a set $X_v$ of own predictors, and let node $u$ carry predictors
$X_u$. For a set $S$ of predictors let $Q_v(S)$ be the minimal expected
squared error in predicting $Y_v$ from $S$ within a fixed model class
that contains constants and is the same for every predictor set, so that
$Q_v(X_v,X_u)\le Q_v(X_v)\le\operatorname{Var}(Y_v)$.

\begin{definition}[Pairwise weight]\label{def:W}
\[
W(v,u)=\frac{Q_v(X_v)-Q_v(X_v,X_u)}{\operatorname{Var}(Y_v)} ,
\]
the fraction of the target's total variance corresponding to the
incremental predictive gain from $u$ beyond the target's own predictors.
\end{definition}

\begin{proposition}[Properties]\label{prop:Wprops}
\begin{enumerate}[label=(\roman*),leftmargin=2em]
\item $0\le W(v,u)\le Q_v(X_v)/\operatorname{Var}(Y_v)\le1$.
\item $W(v,u)$ depends only on $(Y_v,X_v,X_u)$, so (W1) and (W2) hold.
\item In the linear class, if the predictor blocks $X_u$ ($u\ne v$) are
mutually uncorrelated and uncorrelated with $X_v$, then
$\sum_{u}W(v,u)\le Q_v(X_v)/\operatorname{Var}(Y_v)\le1$.
\end{enumerate}
\end{proposition}
\begin{proof}
(i) and (ii) follow from nesting and from the definition. (iii) Let
$r=Y_v-P_{X_v}Y_v$, with $\operatorname{Var}(r)=Q_v(X_v)$, where $P_S$
is the best linear predictor from $S$. Each $X_u$ is uncorrelated with
$X_v$, so $\operatorname{Cov}(r,X_u)=\operatorname{Cov}(Y_v,X_u)$ and
$Q_v(X_v,X_u)=\operatorname{Var}(r-P_{X_u}r)$, hence
$Q_v(X_v)-Q_v(X_v,X_u)=\operatorname{Var}(P_{X_u}r)$. The blocks are
mutually uncorrelated, so the variances of their projections of $r$ add
and are at most $\operatorname{Var}(r)$. Divide by
$\operatorname{Var}(Y_v)$. \qedhere
\end{proof}

Part (iii) depends on the independence of the source blocks. For correlated sources the pairwise gains overlap, since each counts the information the sources share, and their sum can exceed $Q_v(X_v)/\operatorname{Var}(Y_v)$.

\begin{remark}[Baseline-relative variant]\label{rem:rel}
The ratio $W^{\mathrm{rel}}(v,u)=(Q_v(X_v)-Q_v(X_v,X_u))/Q_v(X_v)$ is
dimensionless but equals $W(v,u)/q_v$ with
$q_v=Q_v(X_v)/\operatorname{Var}(Y_v)$, and the baseline $Q_v(X_v)$
contains the signal of every other source that is not in $X_v$. With
independent sources of signal variances $s_k$ and noise variance $\tau^2$, $W^{\mathrm{rel}}$ for source $j$ is $s_j/(\tau^2+\sum_ks_k)$: it is diluted by the other sources, while
$W(v,u_j)=s_j/\operatorname{Var}(Y_v)$ is not. The total-variance
normalization is therefore used as the definition, and the
baseline-relative form appears only as an intermediate quantity for
estimation.
\end{remark}

\begin{remark}[Dependence on the baseline]\label{rem:baseline}
The weight is conditional on the declared own-predictor set $X_v$: a richer $X_v$ leaves less to credit to a source, and a different choice of $X_v$ yields different weights. This is intended, since $W$ measures the gain beyond what the target already has, but it means the weights are only as meaningful as the variable ontology that fixes $X_v$ and $X_u$.
\end{remark}

\subsection{Domain of the regression construction and proxy weights}\label{sec:proxy}

\Cref{def:W} compares nested predictive models for $Y_v$, so it requires that the response $Y_v$ and the source predictors $X_u$ be observed on a common set of units (the same compounds, cohort, sites, or time points). Two consequences follow.

First, an observed gain is not a represented correspondence. A strong predictive association between $X_u$ and $Y_v$ can be present in data while the bodies of knowledge to which $u$ and $v$ belong remain unconnected in $G$; this is the situation of literature-based discovery \cite{swanson}. The score $W(v,u)$ records the operational predictive relevance of the pair, while the crosscut represents their connection in the graph and makes the modeled accessibility explicit. The score is evidence for a possible transfer, not a validation of the transferred explanation; this is the reading of (W1)--(W2) above, and it does not make the crosscut redundant.

Second, the definition applies wherever the source predictors and the target response are observed on common units. Such units can be obtained by measuring or simulating the source predictor on the target system, which is the data-generation step of the staged use below; a pair without such data has no estimate, which is not the same as zero weight. Pairs not yet scored in this way are assigned a \emph{proxy} $\widetilde W(v,u)\ge0$: any fixed nonnegative score, for instance an elicited relevance judgment or a similarity computed from descriptions of the nodes. Because the graph results use $W$ only through (W1) and (W2), they hold with $\widetilde W$, or with the mixture of $W$ on measured pairs and $\widetilde W$ elsewhere, in place of $W$. What changes is the interpretation: a proxy score is no longer a fraction of explained variance, and it must be put on a scale commensurable with the measured weights before the two are combined in one ranking; otherwise the two tiers should be reported separately.

The two tiers support a staged use consistent with the rest of the paper. Proxy weights generate and screen candidate crosscuts; regression-based weights (E1)--(E3) are used on the shortlisted candidates where data permit; joint explanatory analysis follows for those that remain. The estimators are proposed procedures, and their comparative behavior under large-scale screening remains to be assessed. Uncertainty in proxy weights is carried by intervals, as in \Cref{rem:elicited}.

\subsection{The noise floor of the in-sample estimate}

Consider the linear class with $p_v$ own predictors, $p_u$ source
predictors and $n$ samples. Write $\widehat Q_0,\widehat Q_1$ for the
ordinary least squares residual sums of squares without and with
$X_u$, and
\[
T=\frac{(\widehat Q_0-\widehat Q_1)/d_1}{\widehat Q_1/d_2},\qquad
 d_1=p_u,\quad d_2=n-p_v-p_u-1 .
\]

\begin{proposition}[Noise floor]\label{prop:floor}
Suppose the errors are Gaussian, the design has full column rank, and
$X_u$ carries no information about $Y_v$ beyond $X_v$. Then
\[
\frac{\widehat Q_0-\widehat Q_1}{\widehat Q_0}\sim
\mathrm{Beta}\!\left(\tfrac{d_1}{2},\tfrac{d_2}{2}\right),
\qquad
\mathbb E\!\left[\frac{\widehat Q_0-\widehat Q_1}{\widehat Q_0}\right]
=\frac{p_u}{\,n-p_v-1\,}.
\]
\end{proposition}
Under the null, $T\sim\mathrm F_{d_1,d_2}$ and
$(\widehat Q_0-\widehat Q_1)/\widehat Q_0=d_1T/(d_1T+d_2)$,
which has the stated beta distribution and mean $d_1/(d_1+d_2)$.

\subsection{Estimators}

Let $T_{vu}$ be the partial $F$ statistic of the pair (the ratio $T$ above), with the degrees
of freedom $d_1,d_2$ and sample size $n$ of its target, and let
$\hat q_v=\widehat Q_0/\widehat{\operatorname{Var}}(Y_v)$. In the Gaussian fixed-design model with an intercept, homoscedastic errors of variance $\tau^2$, and a correctly specified full linear model, $T_{vu}$ is noncentral $\mathrm F$ with parameter $\lambda_{vu}=\|g\|^2/\tau^2$, where $g$ is the part of the mean response vector lying in the span of $X_u$ after the intercept and $X_v$ are projected out: the squared size of the contribution of $X_u$ beyond $X_v$ in units of the full-model error variance. The population weight is related to $\lambda_{vu}$ as follows. Let $s_{vu}=\|g\|^2/n$ be the explained variance per unit carried by $g$, and identify $s_{vu}$ with the population gain $Q_v(X_v)-Q_v(X_v,X_u)$ and $\tau^2$ with $Q_v(X_v,X_u)$; this holds when the empirical second moments of the design converge to their population values. Then $Q_v(X_v)=\tau^2+s_{vu}$, the baseline-relative gain is $\pi_{vu}=s_{vu}/(s_{vu}+\tau^2)=\lambda_{vu}/(\lambda_{vu}+n)$, and $W(v,u)=q_v\pi_{vu}$ exactly. At finite $n$ the expected residual sum of squares of the reduced fit is $\|g\|^2+(n-p_v-1)\tau^2$, so $n$ is replaced by $n-p_v-1$ and the relation is an approximation of relative order $p_v/n$. If the full model is misspecified, $\lambda_{vu}$ also absorbs the misspecification and no longer measures the contribution of $X_u$ alone. Three estimators are used for a scalar response; (E4) and (E5), in \Cref{sec:mmlr,sec:cat}, cover vector and categorical responses. Here $Q_v$ and $q_v$ denote population quantities, whereas hatted residual sums of squares, variances, and baseline fractions are sample estimates. The noise-floor calculation concerns the distribution of these sample quantities under the null; it does not redefine the population weight.

\paragraph{(E1) Signed noncentrality correction.}
Since $\mathbb E[T]=\frac{d_2}{d_2-2}\cdot\frac{d_1+\lambda}{d_1}$ for
$d_2>2$,
\[
\hat\lambda=d_1\Bigl[\tfrac{d_2-2}{d_2}T-1\Bigr]
\]
is unbiased for $\lambda$. If the baseline fraction $q_v$ is treated
as known, the transformation $q_v\hat\lambda/(\hat\lambda+n)$ has
the corresponding plug-in Jensen bias, of order
$\operatorname{Var}(\hat\lambda)/n^2$ when $\hat\lambda$ is small
relative to $n$. In practice $q_v$ is replaced by $\hat q_v$; this
adds estimation error and a possible covariance term, so the resulting
weight estimator is approximate rather than exactly unbiased.
Individual estimates may be negative. This is compatible with using
signed estimates in $F_G$ and $\sig(J)$, which are linear in the weights.
It does not imply that estimation errors cancel in an aggregate; their
covariance and uncertainty still need to be assessed. Only the true weights are required to be nonnegative. Rankings computed from signed estimates estimate the population ranking and do not inherit the structural results of the main text, which are stated for fixed nonnegative weights (\Cref{sec:model}).

\paragraph{(E2) Pooled empirical Bayes.} Treat the $\lambda_{vu}$ as draws from a common unknown distribution $\Psi$, with $T_{vu}\mid\lambda_{vu}$ noncentral $\mathrm F(d_1,d_2,\lambda_{vu})$. Estimate $\Psi$ by nonparametric maximum likelihood on a grid of $\lambda$ values (by EM), pooling \emph{all} pairs, and set $\widehat W_{\mathrm{EB}}=\hat q_v\,\mathbb E_{\hat\Psi}[\lambda/(\lambda+n)\mid T_{vu}]$. This is nonnegative and shrinks noisy pairwise estimates toward the pooled distribution. It gives a posterior interval for each weight conditional on the plug-in baseline estimate $\hat q_v$; uncertainty in $q_v$ must be propagated separately for an unconditional interval. Pooling is possible because a graph provides many pairs; $(d_1,d_2,n)$ may vary by pair in the likelihood, and $\Psi$ may be estimated separately for classes of nodes. 

\paragraph{(E3) Lower confidence bound.}
Let $\lambda_L(T,\alpha_\lambda)$ solve
$P_{\lambda}(T'\ge T)=\alpha_\lambda$, where $T'$ is noncentral
$\mathrm F$ with parameter $\lambda$, or be $0$ when the central
$p$-value is at least $\alpha_\lambda$. This gives a one-sided lower
confidence bound for $\lambda$. Write
$q_v=Q_v(X_v)/\operatorname{Var}(Y_v)$. If $q_v$ is known, set
$q_{v,L}=q_v$; otherwise let $q_{v,L}$ be a lower confidence bound
for $q_v$. Define
\[
W_L(v,u)=q_{v,L}\,\frac{\lambda_L(T_{vu},\alpha_\lambda)}
{\lambda_L(T_{vu},\alpha_\lambda)+n}.
\]
If the $\lambda$ bounds are constructed at level $\alpha_\lambda/m$
for $m$ pairs, they hold simultaneously with probability at least
$1-\alpha_\lambda$. If estimated baseline fractions are used, their
lower bounds must also have simultaneous coverage; combining coverage
$1-\alpha_q$ for the $q_{v,L}$ with coverage $1-\alpha_\lambda$ for
the $\lambda$ bounds gives joint coverage at least
$1-\alpha_q-\alpha_\lambda$ by the union bound. The plug-in choice $q_{v,L}=\hat q_v$ alone does not provide a guaranteed lower bound. The denominator $\lambda_L+n$ may be used in place of $\lambda_L+n-p_v-1$: in the Gaussian fixed-design model the baseline-relative gain is exactly $\lambda/(\lambda+n-p_v-1)$, and $\lambda/(\lambda+m)$ decreases in $m$, so using $n$ can only lower the bound. The coverage statement is therefore exact for the design-based weight $q_v\lambda/(\lambda+n-p_v-1)$; for the population weight $W$ it holds under the convergence of the design moments used to identify the two, and asymptotically otherwise.

\begin{proposition}[Certified significance]\label{prop:cert}
If $W_L\le W$ coordinatewise then $\sig_{W_L}(J)\le\sig_W(J)$ for every
set $J$ of added edges. Consequently, on the event that the component
lower bounds satisfy $W_L\le W$, the significance of every candidate
crosscut is at least its value computed from $W_L$.
\end{proposition}

Indeed, each coefficient of $W(v,u)$ in the pairwise gain is
nonnegative by \Cref{lem:mono}; the gain is therefore nondecreasing
in every coordinate of $W$.

\begin{corollary}[Ranking over a box of weights]\label{cor:box}
Let $\mathfrak W=\prod_{(v,u)}[W^-(v,u),W^+(v,u)]$ be a confidence box
for $W$, and let $C(v,u)=\rho^{d_{G+J}(v,u)}-\rho^{d_{G+J'}(v,u)}$ for two candidates $J,J'$. Then $J$ weakly outranks $J'$ for every $W\in\mathfrak W$
if and only if
\[
\sum_{(v,u)}C^+(v,u)\,W^-(v,u)\ \ge\ \sum_{(v,u)}C^-(v,u)\,W^+(v,u),
\]
with $C^\pm=\max(\pm C,0)$.
\end{corollary}

The margin is $\sum W C$, linear in $W$. Its minimum over the box is
obtained by taking $W^-$ where $C>0$ and $W^+$ where $C<0$.

\begin{remark}[Elicited intervals]\label{rem:elicited}
\Cref{prop:cert,cor:box} use the weights only through coordinatewise bounds $W^-\le W\le W^+$ and do not depend on how the bounds were obtained. For pairs without shared-unit data, $W^-$ and $W^+$ can be elicited bounds for a proxy (with $W^-=0$ where nothing positive can be asserted), so that the box $\mathfrak W$ of \Cref{cor:box} combines statistical confidence intervals on measured pairs with elicited intervals on the others. The inequality $\sig_{W^-}(J)\le\sig_W(J)$ and the ranking criterion of \Cref{cor:box} then hold \emph{conditionally on the elicited bounds being valid}; the probability statement of (E3) covers only the measured pairs. An unmeasured pair with $W^-=0$ contributes no credit to the candidate it favors ($C>0$) and, through $W^+$, its full possible penalty to the candidate it disfavors ($C<0$). A ranking certified over such a box therefore rests on the measured pairs and on pairs with positive elicited lower bounds.
\end{remark}

\begin{center}
\small
\begin{tabular}{p{0.48\textwidth}|p{0.42\textwidth}}
Use & Estimator\\\hline
Estimating a crosscut's value or comparing candidates & (E2), or (E1) when pooling is not available\\
Per-pair statements with uncertainty & (E2) posterior intervals\\
Guaranteeing a minimum value; robust rankings & (E3), \Cref{prop:cert}, \Cref{cor:box}\\
Pairs without shared-unit data & Proxy $\widetilde W$ (\Cref{sec:proxy}) with elicited intervals (\Cref{rem:elicited})\\
Vector-valued responses (multivariate regression) & (E4), \Cref{sec:mmlr}\\
Categorical responses (logistic regression) & (E5), \Cref{sec:cat}
\end{tabular}
\end{center}

\subsection{Vector-valued responses}\label{sec:mmlr}

A node's response may be a vector $Y_v\in\mathbb R^{m}$, $m=m_v\ge1$, modeled by multivariate multiple linear regression. Let $\Sigma_Y=\operatorname{Cov}(Y_v)\succ0$, and let $\Sigma_{\mathrm{red}}$ and $\Sigma_{\mathrm{full}}$ be the residual covariance matrices of the best linear predictors of $Y_v$ from $X_v$ and from $(X_v,X_u)$. By nesting, $\Sigma_{\mathrm{red}}-\Sigma_{\mathrm{full}}\succeq0$.

\begin{definition}[Vector-response weight]\label{def:Wvec}
\[
W(v,u)=\frac1m\operatorname{tr}\Bigl[\Sigma_Y^{-1}\bigl(\Sigma_{\mathrm{red}}-\Sigma_{\mathrm{full}}\bigr)\Bigr].
\]
\end{definition}
For $m=1$ this is \Cref{def:W}. In general it is the mean incremental $R^2$ over the components of the whitened response $\Sigma_Y^{-1/2}Y_v$, an incremental, total-variance-normalized form of the Pillai--Bartlett trace.

\begin{proposition}[Properties of the vector weight]\label{prop:Wvec}
\begin{enumerate}[label=(\roman*),leftmargin=2em]
\item $0\le W(v,u)\le \operatorname{tr}(\Sigma_Y^{-1}\Sigma_{\mathrm{red}})/m\le1$.
\item $W(v,u)$ is unchanged if $Y_v$ is replaced by $AY_v$ for any nonsingular $A$, and it depends only on $(Y_v,X_v,X_u)$, so (W1) and (W2) hold.
\item In the linear class, if the predictor blocks $X_u$ ($u\ne v$) are mutually uncorrelated and uncorrelated with $X_v$, then $\sum_uW(v,u)\le\operatorname{tr}(\Sigma_Y^{-1}\Sigma_{\mathrm{red}})/m\le1$.
\end{enumerate}
\end{proposition}
\begin{proof}
(i) The trace of a product of a positive definite and a positive semidefinite matrix is nonnegative. Since $\Sigma_{\mathrm{full}}\succeq0$, $\operatorname{tr}[\Sigma_Y^{-1}(\Sigma_{\mathrm{red}}-\Sigma_{\mathrm{full}})]\le\operatorname{tr}(\Sigma_Y^{-1}\Sigma_{\mathrm{red}})$, and $\Sigma_{\mathrm{red}}\preceq\Sigma_Y$ gives $\operatorname{tr}(\Sigma_Y^{-1}\Sigma_{\mathrm{red}})\le m$. (ii) Under $Y_v\mapsto AY_v$ the best linear predictors transform by $A$ and the three covariance matrices by $\Sigma\mapsto A\Sigma A^{\mathsf T}$, and the trace is invariant: $\operatorname{tr}[(A\Sigma_YA^{\mathsf T})^{-1}A\Delta A^{\mathsf T}]=\operatorname{tr}[\Sigma_Y^{-1}\Delta]$. (iii) Let $r=Y_v-P_{X_v}Y_v$, so $\operatorname{Cov}(r)=\Sigma_{\mathrm{red}}$. Each $X_u$ is uncorrelated with $X_v$, so the best linear predictor from $(X_v,X_u)$ is $P_{X_v}Y_v+P_{X_u}r$ and $\Sigma_{\mathrm{red}}-\Sigma_{\mathrm{full}}=\operatorname{Cov}(P_{X_u}r)=:S_u$. The blocks are mutually uncorrelated, so the projections $P_{X_u}r$ are mutually uncorrelated and $\sum_uS_u=\operatorname{Cov}(\sum_uP_{X_u}r)\preceq\operatorname{Cov}(r)=\Sigma_{\mathrm{red}}$. Taking $\operatorname{tr}(\Sigma_Y^{-1}\,\cdot\,)/m$ gives the claim. \qedhere
\end{proof}

\emph{Scholium.} The vector construction preserves the meaning of an
incremental relevance weight when a response has several coordinates.
Whitening by the total response covariance makes the trace normalization
invariant to nonsingular changes of response coordinates, while averaging
over the $m$ whitened directions recovers the scalar weight when $m=1$.
Under the additional orthogonality assumptions in (iii), the contributions
of distinct source blocks obey a total-variance budget: together they
cannot explain more than the variance left after the target's own
predictors. Without those assumptions, source blocks can overlap in the
response variation they explain, and this additive bound is not assured.

\begin{remark}[Other normalizations]\label{rem:wilks}
The Cox--Snell (Wilks) increment $(|\Sigma_{\mathrm{red}}|-|\Sigma_{\mathrm{full}}|)/|\Sigma_Y|$ is also affine invariant, but it is not additive. Take two uncorrelated unit-variance responses and two mutually uncorrelated sources, each predicting a different response perfectly: each source has weight $1$ and the two together also have weight $1$, whereas the trace form of \Cref{def:Wvec} gives $\tfrac12$ to each and is additive. Hence (iii) fails for the determinant form and only $\sum_uW\le m$ survives.
\end{remark}

\paragraph{Estimation.} Let $\widehat T$ be the centered total SSCP matrix of the $n$ samples of $Y_v$, $\widehat E_0$ and $\widehat E_1$ the residual SSCP matrices of the ordinary least squares fits (with intercept) without and with $X_u$, $\widehat H=\widehat E_0-\widehat E_1\succeq0$, and $\nu=n-p_v-p_u-1$. In the Gaussian fixed-design model with rows of errors i.i.d.\ $N(0,\Sigma)$ and a correctly specified full model, $\widehat H$ and $\widehat E_1$ are independent, $\widehat E_1\sim\mathcal W_m(\nu,\Sigma)$ and $\widehat H$ is noncentral Wishart $\mathcal W_m(p_u,\Sigma;M)$, so that
\[
\mathbb E\widehat H=p_u\Sigma+M,\qquad \mathbb E\widehat E_1=\nu\Sigma .
\]
Here $M\succeq0$ is the SSCP matrix of the contribution of $X_u$ beyond $X_v$. The vector counterpart of $q_v\pi_{vu}$ is $W_n(v,u)=\frac1m\operatorname{tr}(T^{-1}M)$ with $T=\mathbb E\widehat T$; under the same assumptions as in the scalar case, with the error variance replaced by the error covariance $\Sigma$, it agrees with $W$ of \Cref{def:Wvec}, and for $m=1$ with $q_v\pi_{vu}$, up to terms of relative order $p_v/n$ from the degrees-of-freedom correction.

\paragraph{(E4) Signed Wishart correction for vector responses.}
\[
\widehat M=\widehat H-\frac{p_u}{\nu}\,\widehat E_1,\qquad
\widehat W=\frac1m\operatorname{tr}\bigl(\widehat T^{-1}\widehat M\bigr).
\]

\begin{proposition}[Properties of (E4)]\label{prop:E4}
Under the model above:
\begin{enumerate}[label=(\alph*),leftmargin=2em]
\item $\mathbb E\widehat M=M$.
\item $\widehat W$ is unbiased for $W_n(v,u)$ up to the $O(1/n)$ ratio effect of replacing $T$ by $\widehat T$. This holds for fixed $m$, $p_v$ and $p_u$ as $n\to\infty$ under the stated model, since $\widehat T/n$ converges to $T/n$ with fluctuations of order $n^{-1/2}$. In particular its mean is approximately $0$ when $M=0$.
\item The naive estimator $\widehat W_{\mathrm{naive}}=\frac1m\operatorname{tr}(\widehat T^{-1}\widehat H)$ has, under the null $M=0$, mean approximately $q_v\,p_u/(n-p_v-1)$ with $q_v=\operatorname{tr}(T^{-1}\mathbb E\widehat E_0)/m$, for every $m$; for $m=1$ this is $q_v$ times the relative floor of \Cref{prop:floor}.
\end{enumerate}
\end{proposition}
\begin{proof}
(a) is linearity: $\mathbb E\widehat M=p_u\Sigma+M-\frac{p_u}{\nu}\nu\Sigma=M$. (b) follows from (a) with $\widehat T^{-1}$ replaced by $T^{-1}$. (c) Under the null $\mathbb E\widehat E_0=(n-p_v-1)\Sigma$ and $\mathbb E\widehat H=p_u\Sigma$, so $\operatorname{tr}(T^{-1}\mathbb E\widehat H)/m=p_u\,q_v/(n-p_v-1)$. \qedhere
\end{proof}

As with (E1), individual estimates may be negative. This is compatible
with using the signed estimates in $F_G$ and $\sig(J)$, which are linear
in the weights; it does not imply that estimation errors cancel.
Truncation at zero is nonnegative but biased upward under the null.

\emph{Uncertainty.} For $m>1$ there is no exact pivot analogous to the noncentral $\mathrm F$ of (E3). A nonparametric bootstrap over units, resampling $(Y_v,X_v,X_u)$ jointly and recomputing $\widehat T$, $\widehat H$ and $\widehat E_1$, gives interval estimates, and a one-sided percentile bound at level $\alpha/m_{\mathrm{pairs}}$ can supply $W_L$ to \Cref{prop:cert}. The guarantee is then asymptotic, not exact, and \Cref{prop:cert} is applied conditionally on the bootstrap being valid. Pooled empirical-Bayes shrinkage of $\widehat W$ across pairs, as in (E2), has no exact vector analogue and is not developed here.

\emph{Conditioning.} $\widehat T$ must be nonsingular ($n-1\ge m$), and stable ($n\gg m$). Otherwise shrink $\widehat T$ toward its diagonal, or standardize the components and use $\frac1m\sum_k\Delta R_k^2$; this keeps (iii) of \Cref{prop:Wvec} but loses affine invariance.

\subsection{Categorical responses}\label{sec:cat}

A node's response may be categorical with $K\ge2$ classes, modeled by (multinomial) logistic regression fitted by maximum likelihood. For a predictor set $S$ (with intercepts) let $\hat\ell(S)$ be the maximized log-likelihood on the $n$ samples, and let $\hat\ell_0<0$ be that of the intercept-only model; $|\hat\ell_0|=n\widehat H$, where $\widehat H$ is the empirical entropy of the classes in nats. At the population level let $L(S)=\sup_\theta\mathbb E\log p_\theta(Y_v\mid S)$ over the same model class, and let $H(Y_v)>0$ be the entropy of the class distribution, so that the null value is $L_0=-H(Y_v)$.

\begin{definition}[Categorical-response weight]\label{def:Wcat}
\[
W(v,u)=\frac{L(X_v,X_u)-L(X_v)}{H(Y_v)} ,
\]
the reduction in expected log-loss that $u$ achieves beyond the target's own predictors, as a fraction of the null log-loss. Its sample counterpart is $[\hat\ell(X_v,X_u)-\hat\ell(X_v)]/|\hat\ell_0|$, the incremental McFadden $R^2$.
\end{definition}

\begin{proposition}[Properties of the categorical weight]\label{prop:Wcat}
\begin{enumerate}[label=(\roman*),leftmargin=2em]
\item $0\le W(v,u)\le |L(X_v)|/H(Y_v)\le1$.
\item $W(v,u)$ depends only on $(Y_v,X_v,X_u)$, so (W1) and (W2) hold.
\item Suppose the model classes contain the true conditional distributions of $Y_v$ given $X_v$ and given $(X_v,X_u)$, so that $L(S)=-H(Y_v\mid S)$. Then $W(v,u)=I(Y_v;X_u\mid X_v)/H(Y_v)$. If, in addition, the source blocks $X_u$ ($u\ne v$) are mutually independent given $X_v$, then
$\sum_uW(v,u)\le H(Y_v\mid X_v)/H(Y_v)\le1$.
\end{enumerate}
\end{proposition}
\begin{proof}
(i) The model classes are nested, so $L(X_v,X_u)\ge L(X_v)\ge L_0=-H(Y_v)$. A log-probability of a discrete outcome is at most $0$, so $L(X_v,X_u)\le0$, and therefore $0\le W\le -L(X_v)/H(Y_v)\le1$. (ii) follows from the definition. (iii) With $L(S)=-H(Y_v\mid S)$, $W=[H(Y_v\mid X_v)-H(Y_v\mid X_v,X_u)]/H(Y_v)=I(Y_v;X_u\mid X_v)/H(Y_v)$. For the sum, order the sources $1,\dots,k$ and write $X_{<j}$ for those before $j$. By the chain rule and conditional independence of the blocks,
$I(Y_v;X_j\mid X_v,X_{<j})=I(Y_v,X_{<j};X_j\mid X_v)-I(X_{<j};X_j\mid X_v)=I(Y_v,X_{<j};X_j\mid X_v)\ge I(Y_v;X_j\mid X_v)$, because $I(Y_v,X_{<j};X_j\mid X_v)=I(Y_v;X_j\mid X_v)+I(X_{<j};X_j\mid X_v,Y_v)$ and the second term is nonnegative. Hence $\sum_jI(Y_v;X_j\mid X_v)\le\sum_jI(Y_v;X_j\mid X_v,X_{<j})=I(Y_v;X_{1:k}\mid X_v)\le H(Y_v\mid X_v)$. Divide by $H(Y_v)$. \qedhere
\end{proof}
The identification with $I$ is approximate in practice: logistic model classes are not closed under marginalization, so the reduced and full models cannot both be exactly correct in general. Parts (i) and (ii) do not depend on it. The budget in (iii) is a statement about population quantities and is not exact for fitted in-sample values.

\emph{Scholium.} The categorical construction changes the statistical
meaning of the predictive relevance score without changing the graph
model. The weight measures the fraction of the null log-loss removed by adding a source;
when the conditional models are correctly specified, it is normalized
conditional mutual information. The conditional-independence assumption
in (iii) prevents different sources from repeatedly claiming the same
information and supplies an additive information budget. Without that
assumption, pairwise information gains can overlap. In practice, model
misspecification also limits the exact information-theoretic reading,
although nonnegativity and dependence on the specified triple remain.

\begin{remark}[Scale]\label{rem:catscale}
McFadden values are typically lower than linear $R^2$ for comparable explanatory strength. Because $F_G$ sums over targets, categorical and continuous targets should not be combined in one ranking without calibration. Either report $F_G$ separately by target type, or calibrate within each type (for example by its own distribution of $W$) before combining. The graph results themselves require only fixed nonnegative weights, so they are unaffected.
\end{remark}

\paragraph{Estimation.} Let $\mathrm{LR}=2[\hat\ell(X_v,X_u)-\hat\ell(X_v)]$ and $d_1=(K-1)p_u$. Under standard regularity conditions, $\mathrm{LR}$ is asymptotically $\chi^2(d_1)$ under the null and noncentral $\chi^2(d_1,\lambda)$ under local alternatives, where to first order $\lambda\approx2n\,[L(X_v,X_u)-L(X_v)]$. Hence $\mathbb E[\mathrm{LR}]\approx d_1+\lambda$.

\paragraph{(E5) Signed likelihood-ratio correction for categorical responses.}
\[
\widehat W=\frac{\mathrm{LR}-d_1}
{2\,|\hat\ell_0|}.
\]
This is the adjusted-McFadden correction applied to the increment.

\begin{proposition}[Properties of (E5)]\label{prop:E5}
To first order for large $n$ under local alternatives,
\[
\mathbb E\widehat W\approx W(v,u).
\]
Under the null, the naive estimator
\[
\widehat W_{\mathrm{naive}}=\frac{\mathrm{LR}}{2|\hat\ell_0|}
\]
has mean approximately $d_1/(2n\widehat H)$.
\end{proposition}
This follows from $\mathbb E[\mathrm{LR}]\approx d_1+\lambda$, treating $\hat\ell_0$ as fixed at leading order.

As with (E1) and (E4), individual estimates may be negative. This is
compatible with using the signed estimates in the graph functional,
which is linear in the weights, but does not imply that estimation
errors cancel. The statements are asymptotic. There is no exact pivot as in (E3); interval estimates can be obtained by a bootstrap over units, as for (E4), with the same conditional reading of \Cref{prop:cert}. If the full-model fit exhibits separation, so that the maximum likelihood estimate diverges and the gain is inflated, a penalized fit (Firth or ridge) should be used and the correction treated as approximate. A noncentral-$\chi^2$ version of (E2) is plausible for the pooled case but is not developed or tested here.

\emph{Scholium.} The scalar, vector, and categorical estimators share
one statistical difficulty: an in-sample gain is positive on average
even when a source carries no additional information, and the resulting
noise contribution grows with source dimension. The signed corrections
remove this null contribution at the level justified by each model: the
scalar correction uses the noncentral-$F$ framework, the vector correction
is unbiased for its unnormalized signal matrix (with the stated ratio
effect for the weight), and the categorical correction is first-order
unbiased under local alternatives. Individual corrected weights can
therefore be negative even though the population weights are nonnegative.
This is a feature of bias correction, not a claim that relevance itself
is negative; truncating estimates at zero would reintroduce positive
null bias into the sums used by the graph functional.

\section{Path completion on a tree of disconnected fields}\label{app:treeproof}

This appendix states and proves the exact path-completion representation for disconnected fields ($\varepsilon=0$); it is not extended to remote fields here.

\begin{theorem}[Path completion on a tree of fields]\label{thm:tree}
Let the base graph consist of disjoint connected components
$C_1,\dots,C_n$ and let $T$ be a tree on $\{1,\dots,n\}$. For each edge
$f$ of $T$ fix one candidate link $e_f$ between the corresponding
components, and for $S\subseteq E(T)$ put $\Phi(S)=\sig(\{e_f:f\in S\}\mid G)$. For $i\ne j$ let $P_{ij}\subseteq E(T)$
be the edge set of the path in $T$ from $i$ to $j$, and let
$a_{ij}\ge0$ be the total weighted accessibility between $C_i$ and $C_j$
(both orders) when every link of $P_{ij}$ is present. Then
\begin{equation}\label{eq:treerep}
\Phi(S)=\sum_{i<j}a_{ij}\,\mathbf 1\{P_{ij}\subseteq S\}.
\end{equation}
Consequently $\Phi$ is monotone and supermodular, and for every nonempty
$Q\subseteq E(T)$ its Möbius coefficient is
\begin{equation}\label{eq:mobius}
\sum_{A\subseteq Q}(-1)^{|Q|-|A|}\Phi(A)=\sum_{i<j:\ P_{ij}=Q}a_{ij}\ \ge\ 0 .
\end{equation}
\end{theorem}

\emph{Scholium.} The value that two fields obtain
from each other appears only when every link on the path between them
is in place, so complementarity among links is exact and can be of any
order. A chain of three fields gives \Cref{prop:inter}; a star gives the
hub result of \Cref{cor:hub}; a longer path gives a genuine higher-order
complementarity among the links needed to connect its endpoints. The
theorem is for a tree of fields with fixed candidate links. With
alternative routes a link can substitute for another, which is the
substitution half of \Cref{prop:modular}.

\begin{proof}[Proof of \Cref{thm:tree}]
Take $v\in C_i$, $u\in C_j$ with $i\ne j$. In $G+\{e_f:f\in S\}$ they are
connected iff every edge of $P_{ij}$ is in $S$, since the selected
links project onto a subgraph of the tree $T$ and the quotient path is
unique. If any edge of $P_{ij}$ is missing, their term is zero. If all
are present, any shortest route follows the quotient path through the
fixed links and shortest routes inside the components it crosses; a
route that left a component and returned would traverse a link twice and
is not simple. So the distance is determined by $P_{ij}$ alone and the
term is independent of which off-path links are selected. No distance
inside a component is shortened, by the same projection argument, so
$\sig_\circ=0$. Grouping terms by component pair gives
\eqref{eq:treerep}. For $P\subseteq E(T)$ the function
$S\mapsto\mathbf 1\{P\subseteq S\}$ is monotone, and its marginal at $e$
is $1$ exactly when $e\in P$ and $P\setminus\{e\}\subseteq S$; if this
holds for $S$ it holds for every larger $S'\not\ni e$, so the function
is supermodular. A nonnegative combination of such functions is monotone
and supermodular. Möbius inversion of $\Phi(S)=\sum_Qc_Q\mathbf 1\{Q\subseteq S\}$
returns $c_Q$, which is \eqref{eq:mobius}.
\end{proof}

\section{Data for Example~\ref{ex:select}}\label{app:selectdata}
All values were obtained by exact enumeration: for each $\rho$ the
significance of each of the $\binom63=20$ triples was computed from the
pairwise form on the full graph, and greedy selection adds at each step the link of largest marginal significance. Arithmetic was exact (rational $\rho$), so ties are exact ties. Links $0$, $1$ and $3$ all land at $H_4$ and are interchangeable, so greedy selection is tied among them at the second and third steps; the set $\{0,1,4\}$ is its output up to this symmetry, with ties broken by lowest link index. For $\rho\le\tfrac12$ the sets $\{0,3,4\}$ and $\{1,3,4\}$ are equally optimal, and at $\rho=\tfrac12$ the set $\{0,1,3\}$ attains the same value, which is why $\{0,1,4\}$ is optimal for $\rho\le\tfrac12$ and not beyond. For the comb examples of \Cref{app:four,app:weighted,app:returns}, breakpoints were located as roots of the pairwise score differences, and each regime was confirmed by exact evaluation at a rational point inside it, vertices with identical score polynomials being counted as one candidate. A Python script reproducing the enumerations and regime computations, and checking the first-link bilinear form against brute-force recomputation of $F$, is provided as supplementary material.
\begin{center}
\begin{tabular}{c|c|c|c}
$\rho$ & greedy & best & greedy/best\\\hline
$0.2$ & $0.4815$ & $0.4815$ & $1.000$\\
$0.4$ & $1.1773$ & $1.1773$ & $1.000$\\
$0.6$ & $2.4177$ & $2.6266$ & $0.920$\\
$0.7$ & $3.5229$ & $3.9484$ & $0.892$\\
$0.8$ & $5.2393$ & $5.8061$ & $0.902$
\end{tabular}
\end{center}

\section{Coupled placement}\label{app:coupling}
Let $G_1$ be the path $a\!-\!b\!-\!c$ and $G_2$ the path
$\alpha\!-\!\beta\!-\!\gamma$, with pairwise weights $W(\alpha,a)=W(\gamma,c)=1$ and all
other weights zero. The pairwise definition gives
\[
\sig((p,r))=\rho\big[\rho^{\dist(p,a)+\dist(r,\alpha)}+
\rho^{\dist(p,c)+\dist(r,\gamma)}\big].
\]
The nine values are
\[
\sig(a,\alpha)=\sig(c,\gamma)=\rho(1+\rho^4),\quad
\sig(a,\gamma)=\sig(c,\alpha)=\sig(b,\beta)=2\rho^3,
\]
and the remaining four equal $\rho^2+\rho^4$. Since
$1+\rho^4-2\rho^2=(1-\rho^2)^2>0$ and
$(1+\rho^4)-(\rho+\rho^3)=(1-\rho)(1-\rho^3)>0$, the maximizer set is
exactly $\{(a,\alpha),(c,\gamma)\}$, which is not a product set.

\emph{Scholium.} The two attachment points cannot in general be
optimized independently. The value of a placement is determined by
the pair of endpoints because each endpoint jointly controls the
accessibility of the same weighted source--target pairs. Here the two
matching placements are jointly optimal, whereas the mixed placements
are inferior. This contrasts with a fixed-endpoint placement problem,
where the choice of the remaining landing point reduces to maximizing
a single weighted closeness score. With two designable endpoints, the
optimization is genuinely coupled.

\section{The four-vertex theorem under uniform target weights}\label{app:four}

Let the spine be $0\!-\!1\!-\!2\!-\!3$ with $l_i\ge0$ leaves at $i$ (for a
literal tree the $l_i$ are integers; the algebra holds for reals). Under
uniform target weights each leaf is dominated by its parent (\Cref{lem:leaf}),
so only the spine vertices compete:
\begin{align*}
C_0&=1+(1+l_0)\rho+(1+l_1)\rho^2+(1+l_2)\rho^3+l_3\rho^4,\\
C_1&=1+(2+l_1)\rho+(1+l_0+l_2)\rho^2+l_3\rho^3,\\
C_2&=1+(2+l_2)\rho+(1+l_1+l_3)\rho^2+l_0\rho^3,\\
C_3&=1+(1+l_3)\rho+(1+l_2)\rho^2+(1+l_1)\rho^3+l_0\rho^4.
\end{align*}
A \emph{piece} is a maximal open interval in $(0,1)$ on which one
distinct polynomial is the maximum at all but finitely many points; identical polynomials are
one function, and an isolated tie does not end a piece.

\begin{proof}[Proof of \Cref{thm:four}]
Direct subtraction gives
\begin{align*}
C_0-C_1&=\rho(1-\rho)\,[\,l_0-l_1-1-(1+l_2)\rho-l_3\rho^2\,],\\
C_1-C_2&=\rho(1-\rho)\,[\,b+a\rho\,],\\
C_2-C_3&=\rho(1-\rho)\,[\,l_2-l_3+1+(1+l_1)\rho+l_0\rho^2\,],\\
C_0-C_2&=\rho(1-\rho^2)\,[\,l_0-l_2-1-l_3\rho\,],\\
C_1-C_3&=\rho(1-\rho^2)\,[\,1+l_1-l_3+l_0\rho\,],\\
C_0-C_3&=\rho(1-\rho)\,[\,a(1+\rho+\rho^2)+b\rho\,],
\end{align*}
with $a=l_0-l_3$, $b=l_1-l_2$. The first bracket is strictly
decreasing and the third strictly increasing on $(0,1)$ (their derivatives are $-(1+l_2)-2l_3\rho\le-1$ and $(1+l_1)+2l_0\rho\ge1$ for $l_i\ge0$, so strictness holds even when some $l_i=0$); the second, fourth and fifth are affine. Each has at most
one zero unless it vanishes identically. For the last, the zero
condition is $a(1+\rho+1/\rho)+b=0$, and $1+\rho+1/\rho$ is strictly
decreasing on $(0,1)$, so there is at most one zero unless $a=b=0$,
where $C_0\equiv C_3$. Every pair of distinct polynomials therefore
has at most one sign change.

\emph{No return.} If $C_i$ is strictly maximal at $\rho_a<\rho_c$ while a
distinct $C_j$ is strictly maximal at $\rho_b\in(\rho_a,\rho_c)$, then
$C_i-C_j$ is positive, negative, positive at $\rho_a,\rho_b,\rho_c$,
hence changes sign twice, a contradiction. Each polynomial yields at
most one piece.

\emph{Not all four.} If all four were strict maximizers somewhere, every
pair would change sign in $(0,1)$ (the two strictly win on disjoint
intervals). A sign change of $C_1-C_2$ requires $a\ne0$ and
$-b/a=\rho_{12}\in(0,1)$. For $C_0-C_3$, if $a=0$ the bracket is
$b\rho$, which has no sign change unless $b=0$, when $C_0\equiv C_3$.
If $b=0$ and $a\ne0$, the bracket is $a(1+\rho+\rho^2)$ and has no
zero. Thus a sign change of $C_0-C_3$ also requires $a\ne0$, $b\ne0$,
and
\[
-\frac ba=1+\rho_{03}+\frac1{\rho_{03}}>3 .
\]
This is incompatible with $-b/a\in(0,1)$, so at most three vertices
are ever strict maximizers. With no return, at most three pieces.

\emph{Sharpness.} For $(l_0,l_1,l_2,l_3)=(2,3,1,5)$,
\begin{align*}
C_0&=1+3\rho+4\rho^2+2\rho^3+5\rho^4, &
C_1&=1+5\rho+4\rho^2+5\rho^3,\\
C_2&=1+3\rho+9\rho^2+2\rho^3, &
C_3&=1+6\rho+2\rho^2+4\rho^3+2\rho^4,
\end{align*}
and
\begin{align*}
C_3-C_1&=\rho(1-\rho)(1+\rho)(1-2\rho), &
C_1-C_2&=\rho(1-\rho)(2-3\rho),\\
C_2-C_3&=\rho(1-\rho)(2\rho^2+4\rho-3),
\end{align*}
while $C_1-C_0=\rho(1-\rho)(2+2\rho+5\rho^2)$,
$C_2-C_0=5\rho^2(1-\rho^2)$ and $C_3-C_0=\rho(1-\rho)(3+\rho+3\rho^2)$ are
positive on $(0,1)$. The maximizer is vertex $3$ on $(0,\tfrac12)$,
vertex $1$ on $(\tfrac12,\tfrac23)$, and vertex $2$ on
$(\tfrac23,1)$; the root of $C_2-C_3$ near $0.581$ lies below $C_1$ and
is not a transition.
\end{proof}


\section{Nonuniform target weights: explicit profiles}\label{app:weighted}

Take the comb with leaf counts $(2,3,1,5)$: spine $s_0,\dots,s_3$, leaf
groups $a$ (two leaves at $s_0$), $b$ (three at $s_1$), $c$ (one at
$s_2$), $d$ (five at $s_3$); fifteen vertices. Write $\Gamma_i$ for the
target-weighted score of vertex $i$. With $w_j$ the target weight at
$s_j$ and $t_j$ the total target weight on the leaf group at $s_j$,
the four spine scores depend only on these eight aggregates:
\[
\Gamma_i=\sum_{j=0}^3\big(w_j\rho^{|i-j|}+t_j\rho^{|i-j|+1}\big).
\]
All scores below were computed exactly and the envelopes taken over all
fifteen vertices.

\subsection*{Four regimes}
Assign target weight $1$ to $s_0$, $s_2$, one leaf of group $a$, and
every leaf of groups $b$ and $d$; assign zero elsewhere (total $11$):
\begin{align*}
\Gamma_0&=1+\rho+4\rho^2+5\rho^4, &
\Gamma_1&=5\rho+\rho^2+5\rho^3,\\
\Gamma_2&=1+9\rho^2+\rho^3, &
\Gamma_3&=6\rho+4\rho^3+\rho^4.
\end{align*}
Key differences:
\begin{align*}
\Gamma_0-\Gamma_2&=\rho(1-\rho^2)(1-5\rho), &
\Gamma_1-\Gamma_2&=-(1-\rho)(2\rho-1)^2,\\
\Gamma_2-\Gamma_3&=(1-\rho)Q(\rho), &
\Gamma_0-\Gamma_3&=-(1-\rho)(4\rho^3+4\rho-1),\\
Q(\rho)&=\rho^3+4\rho^2-5\rho+1, &
\Gamma_1-\Gamma_3&=-\rho(1-\rho)^2(1+\rho).
\end{align*}
$Q$ has interior roots $\alpha\approx0.2556087$ and $\beta\approx0.7773257$.
The maximizer is $0$ on $(0,\tfrac15)$, $2$ on $(\tfrac15,\alpha)$, $3$ on
$(\alpha,\beta)$, $2$ on $(\beta,1)$. Leaf scores are dominated:
\begin{align*}
\Gamma_0-\Gamma_{a_1}&=\rho^2(1-\rho)(5\rho^2+4), &
\Gamma_0-\Gamma_{a_2}&=(1-\rho)(5\rho^4+4\rho^2+\rho+1),\\
\Gamma_0-\Gamma_{b}&=\rho(1-\rho^2), &
\Gamma_3-\Gamma_{c}&=5\rho(1-\rho^2),\\
\Gamma_0-\Gamma_{d}&=\rho(1-\rho^2)(\rho^2-\rho+1),
\end{align*}
all positive on $(0,1)$. The four-regime sequence $0\to2\to3\to2$ is
therefore the envelope over all fifteen vertices.

\subsection*{Six regimes}
Target-weight aggregates $(w_0,w_1,w_2,w_3;t_0,t_1,t_2,t_3)=(100,6,92,55;\,95,295,45,313)$
(total $1001$), each $t_j$ spread equally over its leaf group:
\begin{align*}
\Gamma_0&=100+101\rho+387\rho^2+100\rho^3+313\rho^4,\\
\Gamma_1&=6+487\rho+195\rho^2+313\rho^3,\\
\Gamma_2&=92+106\rho+708\rho^2+95\rho^3,\\
\Gamma_3&=55+405\rho+51\rho^2+395\rho^3+95\rho^4.
\end{align*}
Pairwise differences:
\begin{align*}
\Gamma_0-\Gamma_1&=-(1-\rho)(313\rho^3+100\rho^2+292\rho-94),\\
\Gamma_0-\Gamma_2&=-(1-\rho)(1+\rho)(313\rho^2+5\rho-8),\\
\Gamma_1-\Gamma_2&=-(1-\rho)(218\rho^2-295\rho+86),\\
\Gamma_0-\Gamma_3&=-(1-\rho)(218\rho^3-77\rho^2+259\rho-45),\\
\Gamma_1-\Gamma_3&=(1-\rho)(1+\rho)(95\rho^2+82\rho-49),\\
\Gamma_2-\Gamma_3&=(1-\rho)(95\rho^3+395\rho^2-262\rho+37).
\end{align*}
The transitions are $(0,2)$ at $\alpha_1\approx0.1520843$; $(2,3)$ at
$\alpha_2\approx0.2134068$ and $\alpha_3\approx0.3838041$; $(1,2)$ at
$\alpha_4\approx0.4250114$ and $\alpha_5\approx0.9281996$. The maximizer
sequence is summarized explicitly below.
\begin{center}
\begin{tabular}{c|c|c}
Regime & Interval & Maximizer\\\hline
1 & $(0,0.1520843)$ & $0$\\
2 & $(0.1520843,0.2134068)$ & $2$\\
3 & $(0.2134068,0.3838041)$ & $3$\\
4 & $(0.3838041,0.4250114)$ & $2$\\
5 & $(0.4250114,0.9281996)$ & $1$\\
6 & $(0.9281996,1)$ & $2$
\end{tabular}
\end{center}
Leaf scores, with $a,b,c,d$ any leaf of the
group, are dominated:
\begin{align*}
\Gamma_0-\Gamma_a&=\tfrac12(1-\rho)(626\rho^4+200\rho^3+774\rho^2+107\rho+105),\\
\Gamma_0-\Gamma_b&=\tfrac53(1-\rho^2)(57\rho+1), &
\Gamma_3-\Gamma_c&=(1-\rho^2)(313\rho+10),\\
\Gamma_0-\Gamma_d&=\tfrac15(1-\rho^2)(475\rho^3+410\rho^2+230\rho+187),
\end{align*}
all positive on $(0,1)$. So six regimes occur over all fifteen vertices,
and the maximizer returns twice to vertex $2$.


\section{Returns on larger structures and counting facts}\label{app:returns}

\subsection*{Returns under uniform target weights}
For a five-vertex spine with leaf counts $(5,0,5,4,6)$,
\[
C_2-C_3=\rho(1-\rho)(5\rho^2-5\rho+1),
\]
with roots $\rho=(5\mp\sqrt5)/10\approx0.2764,\,0.7236$. Among all
vertices (leaves are dominated under uniform target weights) the maximizer is
vertex $2$ at $\rho=0.1$, vertex $3$ at $\rho=0.5$, and vertex $2$ again
at $\rho=0.9$.
The comb has $5+20=25$ vertices. Hence the four-vertex no-return property is specific to that architecture.

\subsection*{Regime counts}
For a fixed finite graph and nonnegative target weights $w$, let
$\Gamma_i(\rho)$ be the score of candidate $i$. Let
$M_{\mathrm{sp}}$ and $M_{\mathrm{full}}$ denote the maximum number
of regimes, over all nonnegative target-weight profiles, for the four
spine candidates and for all fifteen vertices of the comb above.

\begin{proposition}[Ceilings]\label{prop:ceil}
For a graph with $n$ candidates whose scores have degree at most
$\delta$, the number of regimes is at most $\binom n2(\delta-1)+1$.
Hence $M_{\mathrm{sp}}\le 19$ and $M_{\mathrm{full}}\le 421$ for the comb
with leaf counts $(2,3,1,5)$.
\end{proposition}
\begin{proof}
Every score satisfies $\Gamma_i(1)=\sum_vw(v)$, so every pairwise
difference has the factor $(1-\rho)$. A nonzero difference of degree at
most $\delta$ therefore has at most $\delta-1$ zeros in $(0,1)$,
counting multiplicity. Every transition point of the maximizer is a
zero of at least one pairwise difference. Repeated roots are counted
with multiplicity, while coincident transition points can only reduce
the number of distinct regime boundaries; pairs with identical scores
contribute no isolated transitions. For the four spine candidates
$n=4$, $\delta=4$ ($6\cdot3+1=19$); for all fifteen vertices $n=15$,
$\delta=5$ ($105\cdot4+1=421$).
\end{proof}

\begin{proposition}[Decidability]\label{prop:decid}
For a fixed finite graph, the maximum number of regimes over all
nonnegative target-weight profiles $w$ with $\sum_vw(v)=1$ is
computable. The normalization loses no generality, since multiplying
$w$ by a positive constant does not change which candidate maximizes.
\end{proposition}
\begin{proof}
A regime word $q=(q_1,\dots,q_P)$ with $q_k\ne q_{k+1}$ is realizable
iff there exist target weights $w\ge0$ with $\sum_vw(v)=1$ and
$0=\rho_0<\rho_1<\dots<\rho_{P-1}<\rho_P=1$ such that
\begin{itemize}[leftmargin=2em]
\item $\Gamma_{q_k}(\rho_k)=\Gamma_{q_{k+1}}(\rho_k)$ for $1\le k<P$, and
\item $\Gamma_{q_k}(\rho)\ge\Gamma_j(\rho)$ for every $k$, every
$\rho\in(\rho_{k-1},\rho_k)$, and every candidate $j\ne q_k$ (candidates with identical score polynomials being one function, so that $\Gamma_{q_k}$ exceeds any other $\Gamma_j$ except at finitely many points).
\end{itemize}
Each $\Gamma_i$ is a polynomial in $\rho$ whose coefficients are linear
in the target weights $w$, so this is a first-order sentence over the reals built from
polynomial equalities and inequalities, with quantifiers over
the target weights $w$, over the $\rho_k$, and over $\rho$. By Tarski--Seidenberg
quantifier elimination its truth is decidable. By \Cref{prop:ceil} only
words up to the ceiling length need be tested, and there are finitely
many.
\end{proof}
\begin{remark}
This is a statement about computability. Quantifier elimination is not
an efficient algorithm, and the result gives no practical method for
large graphs.
\end{remark}

\subsection*{Established values}
The target-weight profiles of \Cref{app:weighted} give
$M_{\mathrm{sp}}\ge6$ and $M_{\mathrm{full}}\ge6$. With \Cref{prop:ceil},
\[
6\le M_{\mathrm{sp}}\le19,\qquad 6\le M_{\mathrm{full}}\le421 .
\]

\emph{Scholium.} For a fixed finite architecture, the maximizing
candidate can change only at crossings of finitely many polynomial
score functions. The number of regimes is therefore finite, and the
maximum over target-weight profiles is decidable in principle. The
distinction between decidability and tractability is essential: the
quantifier-elimination argument gives no efficient procedure for large
graphs. The examples establish at least six regimes for both the spine
and the full comb, while the general ceilings leave a substantial gap
to be closed. The four-vertex no-return theorem is architecture-specific;
larger structures can return to an earlier maximizer, even under uniform
target weights.

\end{document}